\documentclass[10pt,twocolumn,letterpaper]{article}

\usepackage[pagenumbers]{cvpr}
\usepackage{latexml}

\usepackage[utf8]{inputenc}
\usepackage[T1]{fontenc}
\usepackage{amsfonts,microtype,pifont,makecell,multirow,colortbl,array,ragged2e,tabularx}
\usepackage{dblfloatfix}

\usepackage{placeins}
\usepackage{xcolor}
\definecolor{darkgreen}{HTML}{003B00}
\definecolor{darkgray}{HTML}{333333}
\newcommand{\cmark}{\ding{51}}
\newcommand{\xmark}{\ding{55}}
\newcolumntype{Y}{>{\centering\arraybackslash}X}
\newcolumntype{P}[1]{>{\justifying\arraybackslash}p{#1}}
\newcolumntype{C}[1]{>{\centering\arraybackslash}p{#1}}
\DeclareUnicodeCharacter{2193}{\ensuremath{\downarrow}}
\DeclareUnicodeCharacter{2191}{\ensuremath{\uparrow}}
 
\definecolor{cvprblue}{rgb}{0.21,0.49,0.74}
\usepackage[pagebackref,breaklinks,colorlinks,allcolors=cvprblue]{hyperref}
\usepackage[capitalize]{cleveref}

\iflatexml
  \newcommand{\arxivfigure}[2][]{\includegraphics[#1]{images/html/#2.pdf}}
\else
  \newcommand{\arxivfigure}[2][]{\includegraphics[#1]{images/#2.pdf}}
\fi

\def\confName{CVPR}
\def\confYear{2027}
\title{GeneMorphGen: Gene Expression-Aware Reference-Guided Conditional Generation for 3D Neuron Morphology}
\iflatexml
\makeatletter
\lx@add@author{Karina Kuang}
\lx@add@affiliation{The University of Sydney}
\lx@add@author{Yaxuan Song}
\lx@add@affiliation{The University of Sydney}
\lx@add@author{Xuanhua Yin}
\lx@add@affiliation{The University of Sydney}
\lx@add@author{Yuqian Chen}
\lx@add@affiliation{Brigham and Women's Hospital, Harvard Medical School}
\lx@add@author{Lauren J. O'Donnell}
\lx@add@affiliation{Brigham and Women's Hospital, Harvard Medical School}
\lx@add@author{Ying Zhou}
\lx@add@affiliation{The University of Sydney}
\lx@add@author{Runkai Zhao\textsuperscript{\textdagger}}
\lx@add@affiliation{The University of Sydney}
\lx@add@author{Weidong Cai\textsuperscript{\textdagger}}
\lx@add@affiliation{The University of Sydney}
\lx@add@address{%
  \href{mailto:kkua9407@uni.sydney.edu.au}{kkua9407@uni.sydney.edu.au},\enspace
  \href{mailto:runkai.zhao@sydney.edu.au}{runkai.zhao@sydney.edu.au},\enspace
  \href{mailto:tom.cai@sydney.edu.au}{tom.cai@sydney.edu.au}}
\makeatother
\else
\author{
Karina Kuang\textsuperscript{1}\quad
Yaxuan Song\textsuperscript{1}\quad
Xuanhua Yin\textsuperscript{1}\quad
Yuqian Chen\textsuperscript{2}\\
Lauren J. O'Donnell\textsuperscript{2}\quad
Ying Zhou\textsuperscript{1}\quad
Runkai Zhao\textsuperscript{1}\thanks{Corresponding authors.}\quad
Weidong Cai\textsuperscript{1}\footnotemark[2]\\
\textsuperscript{1}The University of Sydney \quad
\textsuperscript{2}Brigham and Women's Hospital, Harvard Medical School\\
{\tt\small kkua9407@uni.sydney.edu.au\quad runkai.zhao@sydney.edu.au\quad tom.cai@sydney.edu.au}
}
\fi

\begin{document}
\maketitle
\begin{abstract}
  Neuronal morphology is closely linked to transcriptomic identity, yet existing generative models for 3D neuron synthesis rely solely on morphological signals, ignoring underlying molecular context. We investigate whether transcriptomic conditioning can improve neuron morphology synthesis fidelity beyond morphology-only frameworks by formulating the task as reference-guided conditional generation. Specifically, we propose \textbf{GeneMorphGen}, a multimodal framework for autoregressive 3D morphology generation that reconstructs variations of reference morphologies while conditioned on single-cell transcriptomic profiles. To address the sparsity and noise of high-dimensional gene expression, we leverage biological process gene sets as a structured inductive bias. This enforces the learning of biologically interpretable latent factors that affect cellular morphology. We design a cross-attention module that combines gene-set-level transcriptomic representations by modelling their interactions. The resultant, compact and biologically grounded transcriptomic embedding is integrated with spatial geometric priors, utilising biological signals to guide the local generation of branching structures. Experiments are conducted on the M1-EXC, M1-INH and VISp datasets, demonstrating that GeneMorphGen consistently improves morphometric fidelity, generating in silico reconstructions that exhibit higher morphological alignment with biological reference structures than state-of-the-art unimodal baselines. Code will be released soon.
\end{abstract}
 \vspace{-5pt}
\vspace{-1em}
\section{Introduction}\label{sec:introduction}

\begin{figure}[!t] 
\centering
\arxivfigure[width=\linewidth,keepaspectratio]{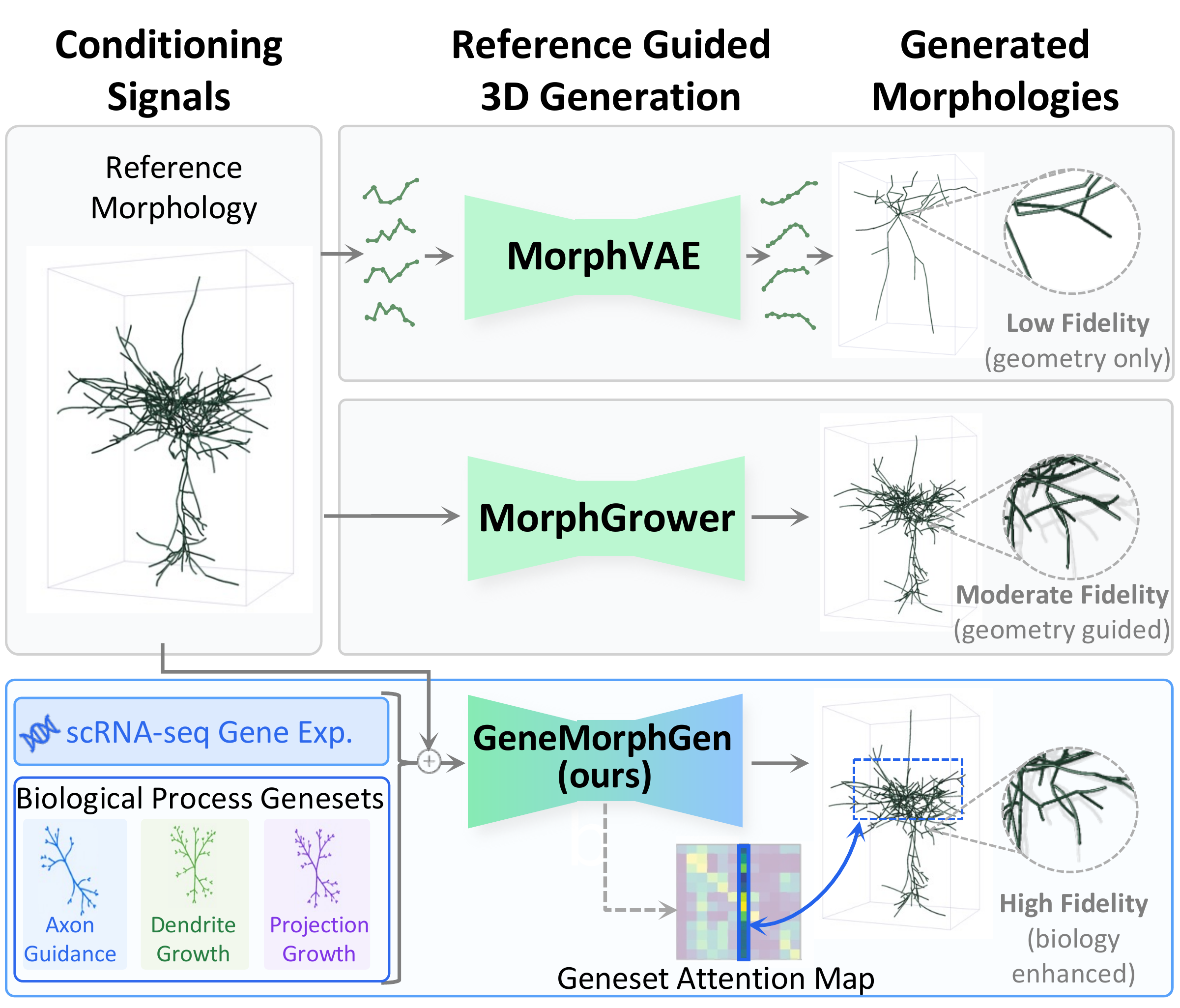}
\caption{\textbf{Learning-based reference-guided 3D neuron morphology generation.} Existing reference-guided models condition synthesis on morphological geometry alone, despite evidence that transcriptomic programs shape neuronal structure. GeneMorphGen integrates morphology-relevant gene expression profiles with geometric context to improve realism and support transcriptomic–morphological interpretability. Zoomed-in comparisons (generated in \textcolor{darkgreen}{dark green}; reference in \textcolor{darkgray}{grey}) illustrate progressively improved reconstruction fidelity to the biological reference neuron, from geometry-only to biology-enhanced conditioning.}
\label{fig:graphical_abstract}
\vspace{-15pt}
\end{figure}

Neurons are the fundamental functional units of the brain, where even the activity of a single neuron can exert measurable influence on circuit state and behaviour~\cite{wang_triggering_2026}. Consequently, modelling neuronal circuits with single-neuron resolution is essential for studying brain function and dysfunction at levels of detail unattainable with population-level approaches. In particular, the 3D morphology of neurons constrain brain connectivity and signal propagation~\cite{reimann_spatial_2026}, making accurate morphological representations a prerequisite for biologically faithful circuit modelling and simulation~\cite{billeh_systematic_2020}. While direct morphology reconstruction from microscopy images~\cite{peng_bigneuron_2015, zhao_pointneuron_2023,mo_llm-enhanced_2026,cheng_neuroseg_2026,yan_neurorefiner_2026} remains the gold standard for biological faithfulness, generative modelling offers a more flexible and cost-effective alternative. Crucially, its utility depends on preserving anatomical fidelity for biologically meaningful simulation and digital neuron modelling.

Traditional approaches to 3D neuron morphology synthesis are sampling-based~\cite{ da_fontoura_costa_growth-driven_2005, palombo_generative_2019} or growth-rule-based~\cite{cuntz_one_2010, bingham_roots_2020, kanari_computational_2022}, which can capture certain statistical features. However, these methods rely on heuristic constraints and hand-tuned parameters, limiting their generalisation across diverse neuronal cell types. More recently, data-driven generative methods~\cite{laturnus_morphvae_2021, yang_morphgrower_2024, Zhu_2025_ICCV, rieger_mogen_2025} demonstrated superior expressivity by learning structural features directly from distributions. These advance neuron synthesis through either reference-guided frameworks targeting morphological fidelity~\cite{laturnus_morphvae_2021, yang_morphgrower_2024}, as shown in the first two models of \Cref{fig:graphical_abstract}, or de novo generation approaches~\cite{Zhu_2025_ICCV, rieger_mogen_2025} emphasising diversity. However, both remain confined to morphology-only signals. By ignoring the transcriptomic regulatory programs that intrinsically govern neurite outgrowth~\cite{scala_phenotypic_2021, sorensen_connecting_2026}, they decouple structural phenotype from molecular identity, reducing morphology generation to statistical interpolation rather than biologically grounded synthesis. This motivates incorporating transcriptomic signals as complementary conditioning to enhance biological fidelity. Recent successes of multimodal fusion in biomedical applications~\cite{chen_intervention-aware_2026, willeke_omnimouse_2026, wang_epdiff_2026, hasan_multiple_2026} further support this direction by enhancing downstream tasks through modelling multimodal relationships. A similar trend is also observed across computational single-neuron studies~\cite{du_integrating_2026, xiong_reconstruction_2025, hao_giclmorph_2026, shewarega_momo_2026, shah_graphformer_2026, sang_brainconnect_2026, chen_neuron_2026}, where multiple complementary modalities are increasingly integrated to enrich downstream neuron analysis. Motivated by both the biologically-established relationship between neuronal morphology and transcriptomics, as well as the successes of multimodal fusion in biological domains, we formulate neuronal synthesis as a reference-guided, multimodal conditional generation task. This enables us to evaluate the transcriptomic contributions by improvements in morphometric fidelity over morphology-only baselines. 

Integrating transcriptomic and morphological modalities introduces several challenges. Transcriptomic data are high-dimensional, noisy, and include many genes unrelated to morphology, which can obscure relevant generative signals. To address these challenges, we propose GeneMorphGen, a multimodal framework that conditions reference-guided 3D neuron morphology generation on biologically meaningful transcriptomic and morphological context. Generation is achieved through conditional sampling of variations around a given reference morphology. To reduce transcriptomic noise and dimensionality, GeneMorphGen encodes gene expression using morphology-relevant biological process gene sets, providing interpretable inductive priors that emphasise coordinated molecular programs underlying morphological development. An attention-based fusion component models interactions among gene sets to derive a compact, morphology-informative transcriptomic embedding, which is combined with the structural cue of local ancestral branch geometry. Together, these complementary signals guide autoregressive branch-pair generation toward biologically coherent and transcriptomically informed 3D neuron morphologies. Our contributions can be summarised as:
\begin{itemize}
    \item We propose GeneMorphGen, a reference-guided multimodal framework for conditional 3D neuron morphology generation, establishing the feasibility and fidelity benefits of quantitatively integrating transcriptomic expression with morphological context.
    \item We design a conditioning mechanism in which gene-set–based transcriptomic embeddings and ancestral path geometry jointly provide neuron-level and local growth constraints for branch-pair generation. Analyses of gene-set attention patterns reveal biologically meaningful associations between transcriptomic variation and global morphological structure.
    \item We conduct extensive experiments, demonstrating consistent improvement on morphometric fidelity over state-of-the-art unimodal baselines across multiple datasets. Ablation studies further validate our method. 
\end{itemize} 

 \begin{figure*}[!t]

\centering
\arxivfigure[width=\linewidth,height=0.73\textheight,keepaspectratio]{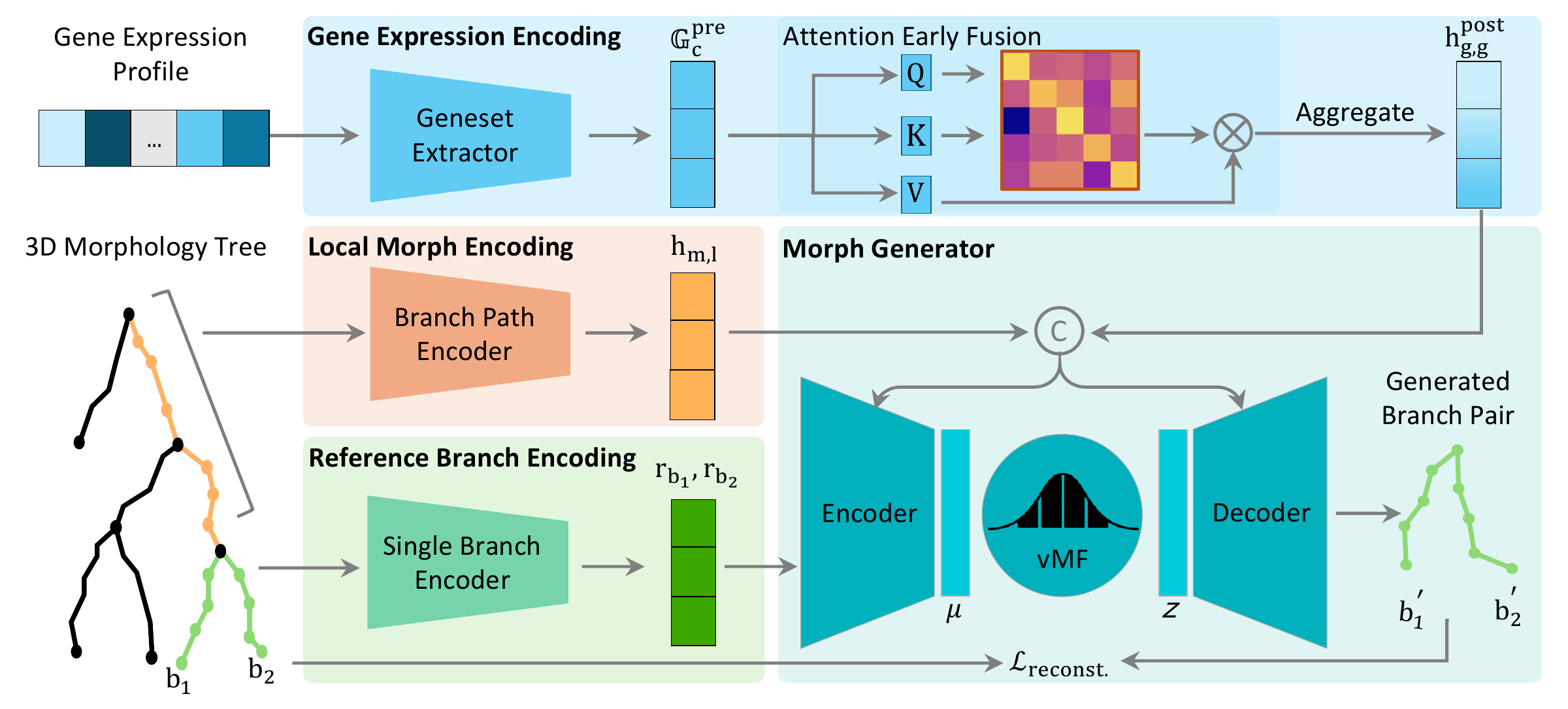}
\caption{\textbf{GeneMorphGen framework.} Different encoders are applied to construct biologically meaningful, latent representations of transcriptomic and morphological contexts. Specifically, the Geneset Extractor transforms raw gene expression profiles into geneset-based expression vectors $\mathbb{G}_c^{pre}$ for fusion into an interaction-aware gene expression embedding $\mathbf{h}^{post}_{g,g}$. We then integrate it with the local, ancestral path embedding $\mathbf{h}_{m,l}$ captured by the Branch Path Encoder, to provide multimodal context for generation decisions. Under such conditional guidance, the Morph Generator is tasked to iteratively reconstruct 3D target branch pairs $\mathbf{r}_{b_1}$, $\mathbf{r}_{b_2}$. We optimise our framework by minimising the distance-based reconstruction loss $\mathcal{L}_{reconst.}$ between reference and synthesised branch pairs.}
\label{fig:model-diagram}
\vspace{-0.3em}
\end{figure*}
\vspace{-0.3em}
\section{Related Work}\label{sec:related_work}

\subsection{Deep Learning for 3D Morphology Generation} 
Current 3D generation models are largely unimodal and span reference-guided frameworks prioritising structural fidelity versus de novo generation emphasising diversity. Reference-guided generation synthesises new morphologies by referencing an existing morphology provided at inference time. Generation is achieved by stochastically sampling geometric variations from a reference-anchored distribution. MorphVAE~\cite{laturnus_morphvae_2021} employs a vMF-latent-space VAE with an LSTM to model distributions of soma-to-leaf walks around reference walks. However, its fixed-length representations can truncate topological dependencies, while post-hoc merging may introduce unrealistic geometries. MorphGrower~\cite{yang_morphgrower_2024} improves morphological fidelity by preserving the reference topology, generating finer-grained branch pairs and further conditioning reference-guided generation with global topology and local ancestral-path. MorphoGen~\cite{Zhu_2025_ICCV} addresses the adjacent task of unconditional de novo generation via diffusion, prioritising structural diversity rather than reference-controlled fidelity. While valuable, such de novo settings are less suited to evaluating whether transcriptomic signals improve reference-based synthesis, which is achieved by sampling morphological variations around a given reference. MoGen~\cite{rieger_mogen_2025} presents a flow-matching generation method for neuritic fragments instead of complete morphology trees. In a related multimodal direction, MorphNet~\cite{lee_morphnet_2022} predicts 2D morphology from gene expression, but lacks the explicit 3D tree modelling required for high-fidelity neuron morphology generation.

\subsection{Morphology and Transcriptomics Fusion} In single-neuron studies, GeoAdvAE~\cite{du_integrating_2026} applies modality-specific variational autoencoders trained with complementary alignment losses to learn correspondences between transcriptomic and morphological modalities in unpaired data. While it demonstrates the feasibility of cross-modal integration, its potential to improve neuronal morphology synthesis fidelity remains unexplored. Multimodal learning in computational pathology provides a closely related methodological paradigm, where histological morphology and transcriptomics are jointly modelled to capture complementary biological information for improving downstream representations~\cite{song_multimodal_2024, shi_bulk_2026, zhao_decision_2025, yang_h2-surv_2026, sucre_multimodal_2025, zhou_advancing_2026, shi_multi-modal_2025, wang_multimodal_2026}. This synergy is typically achieved via two primary strategies. \textbf{Late fusion} combines modality-specific representations after independent feature extraction~\cite{sucre_multimodal_2025, zhao_decision_2025, wang_multimodal_2026}; however, this approach can struggle to capture the fine-grained, non-linear interactions between local structural motifs and specific molecular signals. In contrast, \textbf{early fusion} models token-level interactions across modalities, using mechanisms such as Transformer-based attention to allow cross-modal information exchange prior to final aggregation~\cite{song_multimodal_2024, shi_bulk_2026, zhou_advancing_2026, shi_multi-modal_2025, yang_h2-surv_2026}. To manage the high dimensionality of transcriptomic data, recent frameworks utilise prototype-based approaches that represent modalities as concept-level tokens, such as pathway gene sets for the extraction of transcriptomic tokens~\cite{song_multimodal_2024, yang_h2-surv_2026, song_rna-fm_2026}. Together, these methods establish an adaptable paradigm for transcriptomic–morphological coupling, providing the necessary framework for conditioning reference-guided 3D neuron synthesis on transcriptomic profiles.

\section{Methodology}\label{sec:method}
In this section, we present the details of our proposed~\textbf{GeneMorphGen} framework for gene expression-aware reference-guided conditional 3D neuron morphology generation, formulating synthesis as reference-based reconstruction with variation. The model aims to improve reconstruction fidelity by leveraging integrated context from local morphological features and cell-wide gene expression profiles to guide generation decisions. An overview of our framework is presented in \Cref{fig:model-diagram}. 

\subsection{Morphology Encoding}\label{sec:morph_encoding}
Neuron reconstruction inputs are preprocessed with single-soma reduction, multifurcation correction, branch smoothing, and resampling to a fixed number of nodes to enhance suitability for downstream computation, consistent with~\cite{yang_morphgrower_2024}. We then apply single branch encoding for each neuron morphology $T$ to abstract away overly fine-grained coordinate details, enhancing higher-level structural modelling of complex neuronal geometry. Given a resampled branch $\mathbf{b}_i = \{\mathbf{n}_i\}_{i=1}^L$ with a length of $L$ nodes, let $\mathbf{n}_i$ denote the $x$, $y$, $z$ coordinates of the $i$-th node in the branch sequence. Each $\mathbf{n}_i$ is first translated to the origin and linearly projected into a $d$-dimensional embedding vector $\mathbf{x}_i$, encoding the geometry of the node. The sequence $\{\mathbf{x}_i\}_{i=1}^L$ is passed through a multi-layer LSTM, updating hidden and cell states as $\mathbf{h}_i, \mathbf{c}_i = \operatorname{LSTM}(\mathbf{x}_i, \mathbf{h}_{i-1}, \mathbf{c}_{i-1})$. The branch representation is given by concatenating the last hidden and cell states, which we denote by the embedding $\mathbf{r}_{b_i} \in \mathbb{R}^{d_r}$, with dimension $d_r = |\textbf{h}_{i}|+|\textbf{c}_i|$. Each branch pair is conditioned on a local morphological context embedding $\mathbf{h}_{m,l} \in \mathbb{R}^{d_r}$, derived from its ancestral branch path sequence $\mathcal{A}=\{a_s,\ldots,a_{p}\}$, where $a_i$ denotes the ancestor branch at layer $i$, $s$ and $p$ indicate the distal ancestor and the immediate parent respectively. We aggregate the ancestor branches into a single, path-level representation by computing an exponential moving average (EMA) over their single branch embeddings starting from $\textbf{r}_{a_s}$, with a decay constant of $0 \le \alpha \le 1$. The EMA operation applies stronger decays to earlier predecessors, reflecting the biological assumption that closer ancestor branches exert greater influence on the morphology of children branches~\cite{yang_morphgrower_2024}.

\subsection{Gene Expression Encoding}\label{sec:gene_encoding}
We encode transcriptomic information into compact, morphology-relevant embeddings using curated gene sets. Given the gene expression profile $\mathbf{e}_c \in \mathbb{R}^{N_g}$ of a neuron $c$, spanning ${N_g}$ genes, we tokenise it into a set of gene-set representations capturing transcriptional processes relevant to neuronal morphology. Specifically, we construct $N_{gs}$ gene-set templates $\{\mathbf{g}_i\}_{i=1}^{N_{gs}}$, each containing $|\mathbf{g}_i|$ gene symbols by combining biological process and HVG gene sets.
\noindent\textbf{Biological Process Gene Sets.} We curate morphology-related Gene Ontology Biological Process (GOBP) gene sets by filtering the full GOBP collection from the Molecular Signatures Database (MSigDB)~\cite{subramanian_gene_2005, castanza_extending_2023} using keywords such as \emph{dendrite}, \emph{axon}, and \emph{projection}, followed by manual selection for relevance to neuronal structural development. This results in $N_{BP}$ interpretable gene sets $\{\mathbf{g}_i\}_{i=1}^{N_{BP}}$ that serve as biologically grounded priors for morphology-relevant transcriptional activities. In our setting, $N_{BP}=11$ and more gene set details are in the supplementary material.

\noindent\textbf{HVG Gene Set.} To complement the curated biological process gene sets, we include a data-driven gene set constructed from highly variable genes (HVGs), selected using the variance-mean modelling approach of~\cite{stuart_comprehensive_2019}. To prevent data leakage, the selection is based on the training data split only. For each gene $i$, a deviation score is computed as:
\begin{equation}\label{eq:seurat-hvg-score}
    \begin{split}
        \delta_i
        &= Var(\frac{\mathbf{w}_i-\bar{w}_i}{\sigma_i}) = \frac{Var(\mathbf{w}_i)}{\sigma_i^2},
    \end{split}
\end{equation}
where $\mathbf{w}_i$ is the expression vector of that gene across all neuron samples, $\bar{w_i}$ is its mean expression count, and $\sigma_i$ is its expected variance predicted by the modelled relationship with the mean. We select the top $k$ genes by deviation score. The resulting HVG gene set $\mathbf{g}_{hvg}$ captures cell-specific transcriptional variation, which may include morphology-related signals overlooked by the biological process sets.

\noindent \textbf{Tokenisation.} Raw gene expression profiles are normalised using depth-count normalisation, shifted log transformation, and Z-score standardisation based on training data statistics. For each gene set $\mathbf{g}_i$ containing $N_{i,g}$ genes, we construct a token $\mathbf{v}_i \in \mathbb{R}^{N_{i,g}}$ via $\mathbf{v}_i=\Lambda(\mathbf{e}_c, \mathbf{g}_i)$, where $\Lambda(\cdot)$ extracts the expression values of constituent genes from $\mathbf{e}_c$. The resulting variable-length token set $\mathbb{G}_c=\{\mathbf{v}_i\}_{i=1}^{N_{gs}}$ forms the gene-set summary in normalised transcriptomic space.

\subsection{Multimodal Fusion}\label{sec:multimodal_fusion}
We fuse transcriptomic and morphological representations using an attention-based early fusion mechanism followed by late fusion via concatenation. Our default configuration, as illustrated in \Cref{fig:model-diagram}, applies early fusion only to gene-set tokens to obtain a unified transcriptomic embedding. Alternatives are examined during ablation in \Cref{sec:ablation}. We first align modality-specific tokens into a shared embedding space with dimension $d_a$ prior to attention. Given a token $\mathbf{t}$, we obtain its pre-attention representation $\mathbf{t}^{pre} = f^{pre}(\mathbf{t})$,
where $f^{pre}$ is a linear projection for morphology embeddings and a self-normalising neural network (SNN) for gene expression embeddings~\cite{song_multimodal_2024}. For a neuron $c$, this yields a morphology token matrix $\mathbb{M}^{pre}_c\in\mathbb{R}^{N_m\times d_a}$, where $N_m$ is the number of morphological embeddings in early attention fusion, and a gene expression token matrix $\mathbb{G}^{pre}_c\in\mathbb{R}^{N_{gs}\times d_a}$.

To integrate and model the interactions between conditioning tokens, we employ an attention-based early fusion module. In the default configuration, a single-head attention layer is applied only over gene-set tokens to capture gene set interactions. For completeness, we present a general formulation that allows attention over a combined set of morphology and gene expression tokens. Given the pre-attention token matrices $\mathbb{M}^{pre}_c$ and $\mathbb{G}^{pre}_c$, we define learnable projection matrices $\mathbf{W}_Q,\mathbf{W}_K,\mathbf{W}_V\in\mathbb{R}^{d_a\times d_a}$ and compute matrix $\mathbf{Q} =\operatorname{CONCAT}_{\text{row}}\!\big(\mathbb{G}^{pre}_c,\mathbb{M}^{pre}_c\big) \cdot \mathbf{W}_Q
\in \mathbb{R}^{(N_{gs}+N_m)\times d_a}$, and similarly for \textbf{K} and \textbf{V}. The attention fusion is given by:
\begin{equation}
\resizebox{0.8\columnwidth}{!}{$\displaystyle \begin{aligned}
\mathbb{F}^{post}
&=
\begin{pmatrix}
\mathbb{G}_c^{post} \\[4pt]
\mathbb{M}_c^{post}
\end{pmatrix}
= \sigma\!\left(\frac{\textbf{Q}\textbf{K}^\top}{\sqrt{d_a}}\right)\textbf{V} \\ & = \sigma\!\left(
\frac{1}{\sqrt{d_a}}
\begin{pmatrix}
\textbf{Q}_g\textbf{K}_g^\top & \textbf{Q}_g\textbf{K}_m^\top \\[3pt]
\textbf{Q}_m\textbf{K}_g^\top & \textbf{Q}_m\textbf{K}_m^\top
\end{pmatrix}
\right)
\begin{pmatrix}
\textbf{V}_g \\[3pt]
\textbf{V}_m
\end{pmatrix},
\end{aligned}
$}\label{eq:attn}
\end{equation}
where $\sigma(\cdot)$ denotes the softmax function. The subscripts $\{g,m\}$ indicate gene expression or morphology tokens. Submatrices with matching subscripts (e.g., $\textbf{Q}_g\textbf{K}_g^\top$) correspond to intra-modal self-attention, while off-diagonal ones capture cross-modal interactions. The resulting post-attention tokens are passed through a shared MLP for fused representation.

Post-attention and non-attended representations are grouped by resolution prior to fusion. Local morphology encodes branch-level context and its embedding is given by $\mathbf{h}_{m,l}$, or $\mathbf{h}_{m,l}^{post}$ when included in attention. Transcriptome provides cell-wide signal and we obtain a unified transcriptomic embedding $\mathbf{h}_{g,g}^{post}$ by averaging the post-attention gene expression tokens $\mathbb{G}_c^{post}$ from early fusion. The final, multimodal conditioning vector for generation guidance is constructed via concatenation $\mathbf{u} = \operatorname{CONCAT}(\mathbf{h}_{m,l},\, \mathbf{h}_{g,g}^{post})$, allowing the generator to jointly leverage both modalities.

\subsection{3D Morphology Generation}\label{sec:generation_model}
We adopt a conditional VAE (CVAE) backbone~\cite{yang_morphgrower_2024} for the generative modelling of branch-pair morphologies. Generation follows the tree topology of a reference morphology, proceeding sequentially from shallow branches near the soma to deeper, more distal branches. At each location, the CVAE generates a geometric variation of the reference branch pair, conditioned on two sources of information: (1) the local morphological context represented by the previously generated ancestral branch path $\mathbf{h}_{m,l}$, and (2) the transcriptomic context derived from the gene-expression profile $\mathbf{h}_{g,g}^{post}$. Formally, given a reference branch pair $(\mathbf{b}_1, \mathbf{b}_2)$ and conditioning embedding $\mathbf{u}$, an encoder $f_{\theta}(\mathbf{z}\mid \mathbf{b}_1,\mathbf{b}_2, \mathbf{u})$ maps these conditions to the mean of a von Mises–Fisher (vMF) distribution:
\begin{equation}
\mathbf{\mu} = \mathbf{W}_{\text{latent}}\cdot \operatorname{CONCAT}(\mathbf{r}_{b_1}, \mathbf{r}_{b_2}, \mathbf{u}),
\end{equation}
with latent dimension $d_l$.
Latent variables $\mathbf{z}_i \sim \mathrm{vMF}(\mu, \kappa)$ are drawn via rejection sampling, where $\kappa \geq 0$ is a fixed concentration hyper-parameter. Averaging five samples of $\mathbf{z}_i$ then yields the final latent vector $\mathbf{z}$.

The decoder $q_{\phi}(\mathbf{b}_1',\mathbf{b}_2' \mid \mathbf{z}, \mathbf{u})$ then reconstructs a branch pair $\mathbf{b}_1', \mathbf{b}_2'$ under the same conditioning context. Each branch is decoded from the latent variables autoregressively via a LSTM. For branch $i\in\{1,2\}$, the latent variables and conditioning vector initialise the LSTM hidden and cell states with: $(\mathbf{h}_0^{\prime(i)}, \mathbf{c}_0^{\prime(i)}) = \mathbf{W}_{\text{state}_i}\cdot\operatorname{CONCAT}(\mathbf{z}, \mathbf{u})$.
Branch coordinates are then sequentially generated with the initial point seeded from the reference branch, and subsequent points decoded by:
\begin{equation}
\mathbf{y}_{t+1}^{(i)}, \mathbf{h}_{t+1}^{\prime(i)}, \mathbf{c}_{t+1}^{\prime(i)}
= \mathrm{LSTM}(\mathbf{y}_t^{(i)}, \mathbf{h}_t^{\prime(i)}, \mathbf{c}_t^{\prime(i)}).
\end{equation}
Each output $\mathbf{y}_{t}^{(i)}$ is mapped back to 3D space using a linear projection, yielding reconstructed branches $\mathbf{b}_i'=\{\mathbf{n}_j^{\prime(i)}\}_{j=1}^L$ for $i\in\{1,2\}$, each with $L$ branch nodes $\mathbf{n}^{\prime(i)}_j$. 

During training, the corresponding branch pair in the reference morphology is used as the reconstruction target, enabling the
model to learn the conditional distribution of branch geometry around the reference. During generation, a new branch pair is predicted from this learned distribution, placed at the corresponding location, and incorporated into the growing morphology. This process represented in \Cref{fig:model-diagram}, is then repeated at the next location until all branch pairs have been generated and assembled into a complete neuronal morphology. Soma branches without local ancestral branch paths are taken from the reference morphology.

\subsection{Learning Objectives}\label{sec:loss}
Our framework is optimised by maximising the Evidence Lower Bound (ELBO):

\begingroup
\setlength{\abovedisplayskip}{5pt}
\setlength{\belowdisplayskip}{5pt}
\begin{equation}
\label{eq:elbo}
\begin{aligned}
\mathcal{L} 
= {} & 
\mathbb{E}_{f_\theta(\mathbf{z}|B, \mathbf{u})}
\!\left[ \log q_\phi(B|\mathbf{z}, \mathbf{u}) \right] 
\\
& - \mathrm{KL}\!\left(
f_\theta(\mathbf{z}|B, \mathbf{u})
\;\|\;
f_\theta(\mathbf{z}|\mathbf{u})
\right),
\end{aligned}
\end{equation}
\endgroup
where $B$ represents reference branches $(\mathbf{b}_1,\mathbf{b}_2)$. The prior $f_\theta(\mathbf{z} \mid \mathbf{u})$ is the uniform distribution $\mathrm{vMF}(\cdot,0)$, reducing the KL term to a constant and thereby preventing KL collapse. This yields a reconstruction-driven objective estimated by minimising the sum of MSE between reference branch pair $(\mathbf{b}_1,\mathbf{b}_2)$ and synthesised branch pair $(\mathbf{b}_1^\prime,\mathbf{b}_2^\prime)$.

\begin{table*}[!t]

\centering
\caption{\textbf{Morphometric results.}
All results are reported as absolute \% differences between generated neurons and real test-set neurons (reference). Bifurcation-related metrics (MASB, MAPS) are not reported for MorphVAE, as its occasionally generated multi-furcations violate metric definitions. \textcolor{red}{Red} and \textcolor{blue}{blue} indicate best and second-best performance. Statistical variability ($\pm$ SEM over held-out test neurons for the underlying mean morphometrics) is provided in the supplementary material.}

\small
\resizebox{\linewidth}{!}{
    \begin{tabular}{c l c c c c c c}
    \toprule
    Dataset & Method
    & \makecell{MBPL\\(\% diff) ↓}
    & \makecell{MMED\\(\% diff) ↓}
    & \makecell{MMPD\\(\% diff) ↓}
    & \makecell{MCTT\\(\% diff) ↓}
    & \makecell{MASB\\(\% diff) ↓}
    & \makecell{MAPS\\(\% diff) ↓} \\
    \midrule
    \addlinespace[1pt]
    \midrule

    \multirow{5}{*}{\rotatebox[origin=c]{90}{M1-EXC}}
    & Reference
    & 0.000 & 0.000 & 0.000 & 0.000 & 0.000 & 0.000 \\
    & TREES
    & 90.018 & 51.361 & 40.263 & 3.296 & 18.291 & 32.216\\
    & MorphVAE
    & 16.591 & 48.176 & 54.089 & 6.219 & -- & -- \\
    & MorphGrower
    & \textcolor{red}{4.854} & \textcolor{blue}{4.212} & \textcolor{blue}{7.679}
    & \textcolor{blue}{0.815} & \textcolor{blue}{4.353} & \textcolor{blue}{1.585} \\
    & \textbf{GeneMorphGen (Ours)}
    & \textcolor{blue}{8.435}
    & \textcolor{red}{2.920}
    & \textcolor{red}{1.679}
    & \textcolor{red}{0.495}
    & \textcolor{red}{2.798}
    & \textcolor{red}{0.422} \\

    \midrule

    \multirow{5}{*}{\rotatebox[origin=c]{90}{M1-INH}}
    & Reference
    & 0.000 & 0.000 & 0.000 & 0.000 & 0.000 & 0.000 \\

    & TREES
    & 87.565 & 24.139 & 39.032 & 6.232 & \textcolor{blue}{1.452} & 11.388 \\

    & MorphVAE
    & 21.729 & 84.400 & 89.501 & 3.410 & -- & -- \\

    & MorphGrower
    & \textcolor{blue}{6.279} & \textcolor{blue}{6.542} & \textcolor{blue}{12.258}
    & \textcolor{blue}{1.411} & 1.626 & \textcolor{blue}{2.412} \\

    & \textbf{GeneMorphGen (Ours)}
    & \textcolor{red}{2.972}
    & \textcolor{red}{3.350}
    & \textcolor{red}{8.095}
    & \textcolor{red}{0.084}
    & \textcolor{red}{0.693}
    & \textcolor{red}{1.388} \\

    \midrule

    \multirow{5}{*}{\rotatebox[origin=c]{90}{VISp}}
    & Reference
    & 0.000 & 0.000 & 0.000 & 0.000 & 0.000 & 0.000 \\
    & TREES
    & 87.930 & 30.406 & 33.433 & 0.840 & 2.264 & 19.351 \\
    & MorphVAE
    & 4.595 & 46.909 & 59.277 & \textcolor{red}{0.453} & -- & -- \\
    & MorphGrower
    & \textcolor{blue}{4.499} & \textcolor{blue}{7.098} & \textcolor{blue}{8.358}
    & \textcolor{blue}{2.402} & \textcolor{blue}{1.640} & \textcolor{blue}{5.686} \\

    & \textbf{GeneMorphGen (Ours)}
    & \textcolor{red}{{2.057}}
    & \textcolor{red}{{3.295}}
    & \textcolor{red}{{4.404}}
    & 2.641
    & \textcolor{red}{{0.018}}
    & \textcolor{red}{{5.418}} \\

    \bottomrule

    \end{tabular}}
\label{tab:morphometric_results}

\end{table*}

\section{Experiments}\label{sec:exp}

\textbf{Datasets and Baselines.} We evaluated GeneMorphGen on three Patch-Seq neuron datasets from the mouse brain: M1-EXC, M1-INH from the primary motor cortex~\cite{scala_phenotypic_2021} and VISp from the visual cortex~\cite{gouwens_integrated_2020}. They consist of 273 excitatory neurons, 371 inhibitory neurons and 574 Cortical GABAergic neurons respectively, with each neuron having a 3D reconstruction and a matched transcriptomic profile. Both datasets sources~\cite{scala_phenotypic_2021, gouwens_integrated_2020} report quality control procedures, where morphologies undergo manual screening to remove undesired artefacts, ensuring the validity of reference morphologies for training and generation. For all datasets, we follow preprocessing for morphology reconstruction SWCs and gene expression data described in \Cref{sec:morph_encoding} and \Cref{sec:gene_encoding}. Specifically, the SWC reconstructions are resampled to 32 nodes per branch sequence. Samples are split at the neuron level into train/test sets using 85/15 ratio for M1-EXC and M1-INH, and 70/30 for the larger-scale VISp to enable more robust held-out evaluation. We follow the procedure detailed in the supplementary material to produce a compact set of 11 morphology-relevant GOBP gene sets. We compare GeneMorphGen with a representative, traditional rule-based method: TREES Toolbox~\cite{cuntz_one_2010} and two state-of-the-art reference-guided conditional generation approaches: MorphVAE~\cite{laturnus_morphvae_2021} and MorphGrower~\cite{yang_morphgrower_2024}. 

\noindent \textbf{Evaluation Metrics.} Consistent with our reference-guided conditional generation setting, we use standard morphometrics~\cite{scorcioni_l-measure_2008, yang_morphgrower_2024} to evaluate conditional structural fidelity between generated and biological reference neurons. These include Mean Branch Path Length (MBPL), Maximum Euclidean Distance (MED), Maximum Path Distance (MPD), Contraction (CTT), Amplitude between Sibling Branches (ASB), and Amplitude between Parent–Child Branches (APS), reported as dataset-level means (e.g., MMPD, MMED). For each metric, we compute the absolute percentage difference from the reference neurons, where lower values indicate closer structural agreement. This reference-based dissimilarity specifically measures whether generated morphologies preserve biologically relevant structures implied by the multimodal conditioning signals.

\noindent \textbf{Implementation Details.} All baseline models are trained using their default settings. All variations of our proposed framework are trained with the Adam optimiser with an initial learning rate of 0.001. We use batch sizes of 256 branch-pair samples on M1-EXC and 128 on M1-INH and VISp, subject to GPU memory constraints. We set $k=500$ for the concentration parameter of the vMF latent distribution. The dimensionalities of morphology and gene expression embeddings, as well as the attention hidden size, are set to 64 according to the architectural details provided in the supplementary material. We applied dropout regularisation, using a rate of 0.5 for the general network layers and 0.25 for those within the attention module. Training proceeds for a maximum number of 200 epochs, with early stopping based on reconstruction loss.

\section{Results}\label{sec:results}
\begin{figure}[!t]
    \centering
    \arxivfigure[width=\columnwidth]{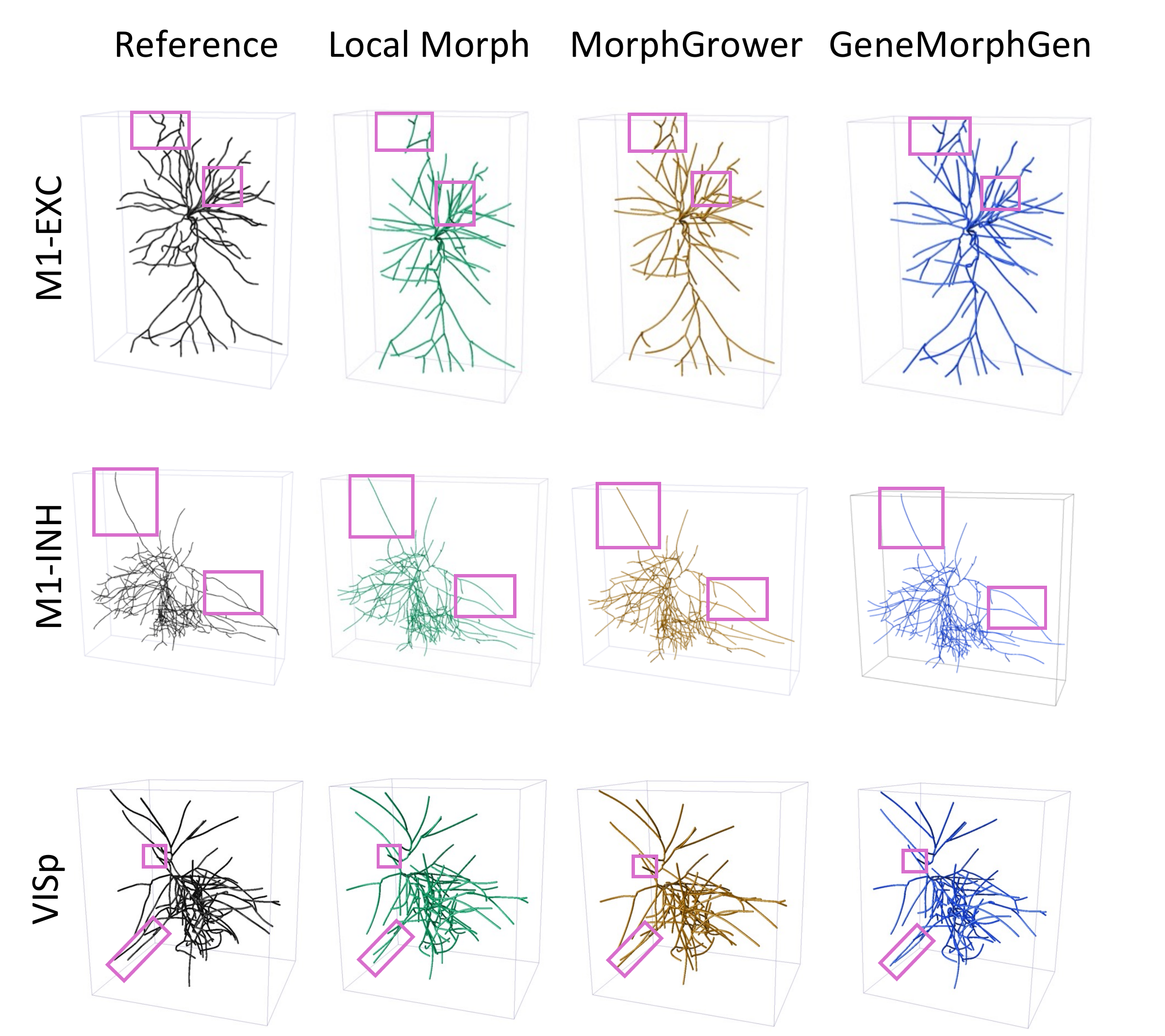}
    \caption{\textbf{Synthesis visualisations.} The columns are colour-coded by the type of conditioning method. Bounding boxes highlight example locations where our framework outperforms the rest in achieving greater fidelity to reference neurons.} 
    \label{fig:synthesis_vis}
    \vspace{-15pt}
\end{figure}

\noindent \textbf{Quantitative Evaluation.} We report reconstruction realism measured by morphometric percentage differences in \Cref{tab:morphometric_results}. Relative to the traditional TREES framework~\cite{cuntz_one_2010}, GeneMorphGen achieves substantial improvements, with gains of up to 85.9\% (MBPL on VISp), highlighting the limitations of hand-crafted growth rules in capturing complex biological neuritic geometry. Compared to MorphVAE~\cite{laturnus_morphvae_2021}, our method enhances biological fidelity from 2.5\% (MBPL on VISp) to 81.4\% (MMPD on M1-INH). These improvements are largely attributable to the branch pair generation scheme, which better preserves neuronal topology than MorphVAE's soma-to-leaf 3D walks. Across all datasets, our gene expression-conditioned model surpasses MorphGrower~\cite{yang_morphgrower_2024} on at least five of six morphometrics, with gains ranging from 0.3\% (MAPS on VISp) to 6.0\% (MMPD on M1-EXC). Consistent improvements are observed in MMED, MMPD, MASB, and MAPS, which capture global spread, maximum path organisation, and spatial angular relationships. These gains in global geometry-oriented metrics suggest transcriptomic conditioning provides a more holistic representation of a neuron’s global morphological state than the partially generated subtree utilised in MorphGrower. Overall, these results indicate that transcriptomic information effectively regularises global neuronal layout, leading to superior geometric coherence in branch generation.

\noindent \textbf{Qualitative Evaluation.} \Cref{fig:synthesis_vis} demonstrates that our multimodal, gene expression and morphology conditioned model reconstructs neuronal structures more faithfully than the local-only configuration. In the highlighted regions, the generated dendrites more closely follow the geometry of the biological reference neuron, indicating that gene-set embeddings capture structural cues that guide branch pair formation toward realistic organisation. Despite not using explicit global morphology to condition synthesis, our method matches, and in several locations surpasses, the realism of MorphGrower~\cite{yang_morphgrower_2024}. This suggests transcriptomic conditioning captures signals associated with global morphological patterns and growth tendencies, helping generated branch pairs remain consistent with the full neuronal structure. In contrast, MorphGrower’s global embedding reflects only the partially generated subtree, providing less complete guidance for subsequent branch synthesis. Additional visualisations are provided in the supplementary material.

\section{Ablation Studies}\label{sec:ablation}

We ablate our framework to evaluate the impact of each component on our method design and to justify the proposed default configuration. Although ablations are conducted on all three datasets and analysed jointly in this section, we report results for M1-EXC in \Cref{tab:ablation_modality_inclusion,tab:ablation_early_fusion_token_participation,tab:ablation_bp_vs_hvg,tab:ablation_attention_m1-exc} for brevity and defer the remaining datasets to the supplementary material.

\noindent \textbf{Effect of Transcriptomic-Morphology  Integration.} We analyse the contribution of different conditioning modalities to faithful 3D neuron morphology reconstruction. As shown in \Cref{tab:ablation_modality_inclusion}, the unconditioned model performs poorly due to the absence of guidance for branching decisions. Incorporating either transcriptomic or local morphological information substantially improves reconstruction fidelity, with local morphology exerting a stronger effect. This is expected, as it matches the output modality and provides immediate structural context for branch-pair synthesis, consistent with biologically known influence of existing structures on neurite growth~\cite{grueber_self-avoidance_2010, pinchas_dendritic_2013}. Nevertheless, augmenting local morphology with transcriptomic conditioning yields the highest overall fidelity, suggesting that neuron-level, morphology-aware transcriptomic features capture complementary cues that enhance neuronal synthesis.

\begin{table}[t]
\centering
\captionsetup{font=small}

\captionsetup{type=table,skip=3pt}
\captionof{table}{\textbf{Ablation on input modality inclusion for M1-EXC.}
We ablate the presence of gene expression (G.E.) and local geometric morphology (G.M.) conditions. \textcolor{red}{Red}/\textcolor{blue}{blue} indicate best/second-best results. Our default configuration is highlighted in orange.}
\label{tab:ablation_modality_inclusion}

{\footnotesize
\setlength{\tabcolsep}{2.0pt}
\renewcommand{\arraystretch}{0.88}
\begin{tabularx}{\columnwidth}{cc|*{6}{>{\centering\arraybackslash}X}}
\toprule
G.E. & G.M & MBPL$\downarrow$ & MMED$\downarrow$ & MMPD$\downarrow$ & MCTT$\downarrow$ & MASB$\downarrow$ & MAPS$\downarrow$ \\
\midrule\midrule
\xmark & \xmark & 323.547 & 455.533 & 606.758 & 21.611 & 21.338 & 33.937 \\
\cmark & \xmark & 229.326 & 45.105 & 213.022 & 26.965 & 78.265 & 82.097 \\
\xmark & \cmark & \textcolor{red}{4.427} & \textcolor{blue}{3.753} & \textcolor{blue}{8.348} & \textcolor{blue}{0.818} & \textcolor{blue}{8.035} & \textcolor{blue}{4.755} \\
\rowcolor{orange!10}
\cmark & \cmark & \textcolor{blue}{8.435} & \textcolor{red}{2.920} & \textcolor{red}{1.679} & \textcolor{red}{0.495} & \textcolor{red}{2.798} & \textcolor{red}{0.422} \\
\bottomrule
\end{tabularx}}

\vskip 6pt  

\captionsetup{type=table,skip=3pt}
\captionof{table}{\textbf{Ablation on local-morphology token participation in early attention fusion for M1-EXC.}
We toggle whether local geometric morphology (G.M.) tokens are included in the early attention fusion block. \textcolor{red}{Red} indicates best results.}
\label{tab:ablation_early_fusion_token_participation}

{\footnotesize
\setlength{\tabcolsep}{2.0pt}
\renewcommand{\arraystretch}{0.88}
\begin{tabularx}{\columnwidth}{c|*{6}{>{\centering\arraybackslash}X}}
\toprule
G.M. & MBPL$\downarrow$ & MMED$\downarrow$ & MMPD$\downarrow$ & MCTT$\downarrow$ & MASB$\downarrow$ & MAPS$\downarrow$ \\
\midrule\midrule
\rowcolor{orange!10}
\xmark & 8.435 & \textcolor{red}{2.920} & \textcolor{red}{1.679} & \textcolor{red}{0.495} & 2.798 & 0.422 \\
\cmark & \textcolor{red}{5.519} & 3.601 & 7.886 & 1.476 & \textcolor{red}{2.205} & \textcolor{red}{0.018} \\
\bottomrule
\end{tabularx}}

\vskip 6pt

\captionsetup{type=table,skip=3pt}
\captionof{table}{\textbf{Ablation on gene-set type for M1-EXC.}
We ablate GO biological-process (BP) gene sets versus highly variable gene set (HVG). \textcolor{red}{Red}/\textcolor{blue}{blue} indicate best/second-best results.}
\label{tab:ablation_bp_vs_hvg}

{\footnotesize
\setlength{\tabcolsep}{2.0pt}
\renewcommand{\arraystretch}{0.88}
\begin{tabularx}{\columnwidth}{cc|*{6}{>{\centering\arraybackslash}X}}
\toprule
BP & HVG & MBPL$\downarrow$ & MMED$\downarrow$ & MMPD$\downarrow$ & MCTT$\downarrow$ & MASB$\downarrow$ & MAPS$\downarrow$ \\
\midrule\midrule
\cmark & \xmark & \textcolor{red}{4.714} & \textcolor{red}{0.786} & 5.618 & \textcolor{blue}{0.609} & \textcolor{blue}{4.742} & \textcolor{blue}{2.449} \\
\xmark & \cmark & \textcolor{blue}{8.120} & 3.916 & \textcolor{blue}{1.916} & 1.282 & 6.272 & 3.032 \\
\rowcolor{orange!10}
\cmark & \cmark & 8.435 & \textcolor{blue}{2.920} & \textcolor{red}{1.679} & \textcolor{red}{0.495} & \textcolor{red}{2.798} & \textcolor{red}{0.422} \\
\bottomrule
\end{tabularx}}

\vskip 6pt

\captionsetup{type=table,skip=3pt}
\captionof{table}{\textbf{Ablation on early attention fusion module for M1-EXC.}
We compare mean pooling and attention-based fusion of gene-set-based gene expression tokens. \textcolor{red}{Red} indicates best results.}
\label{tab:ablation_attention_m1-exc}

{\footnotesize
\setlength{\tabcolsep}{2.0pt}
\renewcommand{\arraystretch}{0.88}
\begin{tabularx}{\columnwidth}{l|*{6}{>{\centering\arraybackslash}X}}
\toprule
Method & MBPL$\downarrow$ & MMED$\downarrow$ & MMPD$\downarrow$ & MCTT$\downarrow$ & MASB$\downarrow$ & MAPS$\downarrow$ \\
\midrule\midrule
Mean pool & \textcolor{red}{4.072} & 3.761 & 7.900 & 0.577 & 2.893 & 0.604 \\
\rowcolor{orange!10}
\textbf{Attention} & 8.435 & \textcolor{red}{2.920} & \textcolor{red}{1.679} & \textcolor{red}{0.495} & \textcolor{red}{2.798} & \textcolor{red}{0.422} \\
\bottomrule
\end{tabularx}}

\vspace{-15pt}
\end{table}

\noindent \textbf{Effect of Modality Participation in Early Attention.} Early attention fusion may be expected to improve alignment between transcriptomic and local morphological modalities by explicitly modelling cross-modal interactions. We evaluate this hypothesis in \Cref{tab:ablation_early_fusion_token_participation} by comparing configurations with and without the local morphology token in early fusion. The results show an even trade-off: each configuration outperforms the other on half of the morphometrics. This indicates that including local morphology in early fusion does not provide a clear benefit. We opt for transcriptomic-only early fusion, favouring architectural simplicity.

\noindent \textbf{Effect of Gene-Set Type: GOBP versus HVG.} We evaluate the contribution of experimentally curated GOBP gene sets and data-driven HVGs in \Cref{tab:ablation_bp_vs_hvg}. While each gene-set type can achieve the best performance on some individual morphometrics (e.g., GOBP on MBPL), their combination provides more consistent gains, ranking within the top two across most metrics. For instance, on the M1-EXC dataset, using both GOBP and HVG attains top-two performance on 5 of 6 morphometrics. This suggests that the HVG gene set captures dataset-specific morphological signals not covered by fixed GOBP categories, supporting the inclusion of both gene-set types in our framework.

\noindent \textbf{Effect of Attention Fusion Module.} 
We ablate the attention fusion method against a mean-pooling baseline over gene-set extracted gene expression tokens to demonstrate the benefit of the attention module. As shown in \Cref{tab:ablation_attention_m1-exc}, applying attention over gene-set tokens visibly outperforms the mean pooling method across the majority of the morphometrics. This suggests that mean pooling overlooks morphology-relevant signals by aggregating gene sets independently, whereas our attention module captures interactions among molecular programs that may jointly influence neuronal morphology.

\vspace{-0.5em}
\section{Interpretability Study}\label{sec:interpretability}
\begin{figure}[!t]

\centering
\arxivfigure[width=\linewidth,height=0.73\textheight,keepaspectratio]{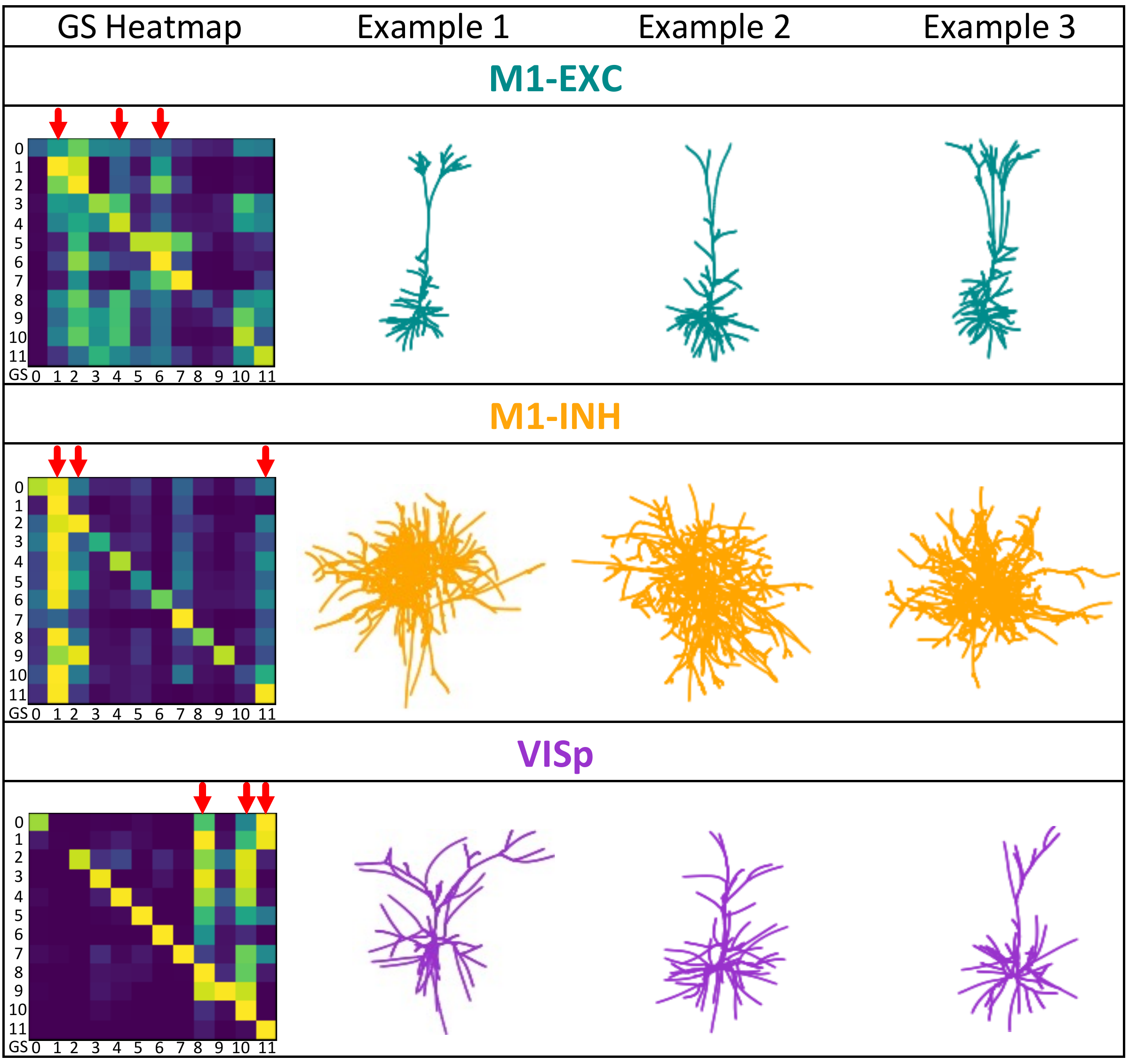}
\caption{\textbf{Dataset-level transcriptomic-morph correlation.} Examples of average gene set attention matrix heatmaps with morphologically similar neurons reveal cross-modal relationships. Red arrows indicate biologically significant gene sets within the top five attended gene sets. Full GS label names, visualisation details, and examples are provided in the supplementary material.} 
\label{fig:interpret_vis}
\vspace{-1.5em}
\end{figure}

We analyse the gene-set attention matrices learned by the model to examine how transcriptomic interactions relate to distinct morphological categories. We perform morphology-aware aggregation of gene-set attention heatmaps by clustering neurons according to morphology embeddings derived from a self-supervised neuron morphology representation model~\cite{sheng_self-supervised_2025}. \Cref{fig:interpret_vis} presents representative morphological clusters and their corresponding gene-set (GS) attention heatmaps across all three datasets. Distinct morphological categories exhibit different GS interaction patterns. Notably, gene sets receiving consistently high attention -- those that most strongly drive transcriptomic conditioning during morphology generation, correspond to molecular processes whose genes are experimentally linked to the structural characteristics observed within each neuronal group.

For example, pyramidal neurons from the M1-EXC cluster exhibit dense, space-filling basal dendrites, consistent with strong model attention to growth- and arborisation-focused BP gene sets: GS1 (dendritic morphogenesis), GS4 (dendritic arborisation), and GS6 (positive regulation of neuron projection development). These gene sets express genes CUX1, TAOK2, and BDNF, which biologically promote dense basal dendritic branching in cortical excitatory pyramidal neurons~\cite{cubelos_cux1_2010, calderon_de_anda_autism_2012, gorski_brain-derived_2003}. An interneuron cluster in the M1-INH dataset displays compact, radially symmetric dendritic tufts, aligning with strong model attention to GS1, GS2 (dendrite development), and the HVG-derived GS11, which include genes maintaining dendritic length and complexity in inhibitory interneurons (Kalrn, CNTNAP2)~\cite{cahill_control_2012, gao_cntnap2_2018}, as well as subtype markers such as Sst~\cite{zhou_characterizing_2020}. In the VISp dataset, a pyramidal neuron cluster with wider arbors and shortened apical trunks aligns with increased attention to projection-related gene sets GS8 (neuron projection arborisation) and GS10 (neuron projection maintenance), containing ROCK1, which restricts apical trunk elongation, and MAP1A, which stabilises dendritic branching~\cite{greathouse_distinct_2018, szebenyi_activity-driven_2005}. The HVG-derived GS11 further includes ARPP21, a promoter of dense, highly branched arbors in upper-layer cortical neurons~\cite{rehfeld_rna-binding_2018}.

Overall, the model’s elevated attention to gene sets whose constituent genes have verified roles in regulating neuronal morphology reflects its ability to prioritise biologically meaningful transcriptomic signals. Crucially, the morphological features associated with these gene sets are visibly expressed in the corresponding neuron samples, indicating that GeneMorphGen captures interpretable and biologically grounded transcriptomic–morphology relationships. 

\vspace{4pt}
\vspace{-1em}
\section{Discussion and Conclusion}\label{sec:discussion_conclusion} 
In this study, we investigated whether transcriptomic signals can quantitatively improve the biological fidelity of synthesised 3D neuron morphologies by formulating neuron synthesis as a reference-guided conditional generation task. Accordingly, we introduced GeneMorphGen, a multimodal framework that integrates morphology-relevant transcriptomic information with structural context through gene-set-based encoding and attention fusion. GeneMorphGen's consistent improvement across multiple datasets demonstrate that integrating transcriptomic and morphological information within a unified, reference-guided framework is computationally feasible and beneficial for synthesis fidelity. Beyond this contribution, our work lays the foundation for multimodal AI models of individual neurons and brain atlases. Such models could learn shared and modality-specific representations to systematically investigate relationships among molecular identity, neuronal structure, and function.

\section{LLM Usage Statement}
GPT-5.6 was used to improve phrasing, grammar, and readability throughout the manuscript. All suggested edits were manually reviewed for approval. 
 {
    \small
    \bibliographystyle{ieeenat_fullname}
    \bibliography{main}
}

\clearpage
\setcounter{page}{1}
\maketitlesupplementary

\noindent This supplementary material provides additional technical and experimental details for GeneMorphGen. We first describe the gene-set curation and composition in \Cref{appx:gs_construction}, followed by the architecture and computational setup in \Cref{appx:architecture_details}. We then report the dataset selection, splits, and distribution analyses in \Cref{appx:dataset_details}. Additional experimental results, extended ablations, and investigative studies, including computational overhead and cross-brain-region adaptation, are presented in \Cref{appx:add_exps}. These are followed by qualitative 3D morphology results in \Cref{fig:morph_vis_appx}. Finally, further interpretability analyses are provided in \Cref{sec:appendix_interpretability}.

\section{Gene-Set Construction}\label{appx:gs_construction}
\subsection{BP Gene-Set Details}\label{appx:BP_list}
We present the resulting GOBP gene sets in \Cref{tab:gobp-list}. Following the keyword-based filtering and selection process described in the main paper, we exclude gene sets for which fewer than 50\% of the gene symbols occur in the gene-expression matrix. Such sets would yield incomplete, low-dimensional transcriptomic representations with limited representational capacity. Only ``GOBP INTERNEURON AXON GUIDANCE'' met this exclusion criterion, with 3 of its 10 genes identified in the gene-expression matrices. This filtering reduced the 7,855 candidate gene sets to $N_{BP}=11$ morphologically relevant transcriptomic feature sets. The definitions and GO-defined hierarchical relationships of the selected GOBP gene sets are summarised in \Cref{tab:go-morph}.

\subsection{HVG and GOBP Gene Sets Comparison} \label{appx:hvg_gobp_comparison}
\raggedbottom
Unlike the curated GOBP gene sets, the HVG gene set is selected in a data-driven,
dataset-specific manner and is therefore not directly associated with predefined
GO biological processes, although individual HVGs may participate in multiple GO
terms. The resulting HVG sets contain 120, 119, and 118 unique genes for M1-EXC,
M1-INH, and VISp, respectively. To examine whether these data-driven features
largely duplicate the curated biological-process priors, we quantify their overlap
with each GOBP gene set in \Cref{tab:hvg_gobp_overlap}.

\begin{table}[!t]
\caption{\textbf{Selected gene sets and gene expression matrix coverage.}}
\label{tab:gobp-list}

\centering
\scriptsize
\setlength{\tabcolsep}{3pt}
\renewcommand{\arraystretch}{1.12}

\begin{tabularx}{\columnwidth}{
    @{}
    l
    >{\raggedright\arraybackslash}X
    r
    @{}
}
\toprule
\textbf{Label}
& \textbf{Gene-set Name}
& \makecell[r]{\textbf{Overlap /}\\\textbf{Total}} \\
\midrule
\midrule
GS0
& GOBP MOTOR NEURON AXON GUIDANCE
& 33 / 35 \\

--
& GOBP INTERNEURON AXON GUIDANCE
& 3 / 10 \\

GS1
& GOBP DENDRITE MORPHOGENESIS
& 189 / 194 \\

GS2
& GOBP DENDRITE DEVELOPMENT
& 323 / 332 \\

GS3
& GOBP DENDRITE SELF AVOIDANCE
& 14 / 14 \\

GS4
& GOBP DENDRITE ARBORIZATION
& 15 / 15 \\

GS5
& GOBP NEGATIVE REGULATION OF NEURON PROJECTION DEVELOPMENT
& 157 / 160 \\

GS6
& GOBP POSITIVE REGULATION OF NEURON PROJECTION DEVELOPMENT
& 230 / 239 \\

GS7
& GOBP NEURON PROJECTION GUIDANCE
& 245 / 262 \\

GS8
& GOBP NEURON PROJECTION ARBORIZATION
& 36 / 37 \\

GS9
& GOBP NEURON PROJECTION ORGANIZATION
& 119 / 124 \\

GS10
& GOBP NEURON PROJECTION MAINTENANCE
& 11 / 14 \\

GS11
& HVG
& \makecell[r]{Dataset dependent} \\
\bottomrule
\end{tabularx}
\end{table}

\begin{table}[!t]
\centering
\scriptsize
\setlength{\tabcolsep}{1.5pt}
\renewcommand{\arraystretch}{0.92}
\captionsetup{skip=2pt}

\caption{\textbf{Overlap between dataset-specific HVG and GOBP gene sets.}
Overlap count denotes the number of shared genes, while overlap percentage
denotes the fraction of genes in the corresponding GOBP set that also occur
in the HVG set. Gene-set labels GS0--GS10 follow
\Cref{tab:gobp-list}.}
\label{tab:hvg_gobp_overlap}

\begin{tabularx}{\columnwidth}{
    @{}
    >{\centering\arraybackslash}p{0.075\columnwidth}
    >{\centering\arraybackslash}p{0.10\columnwidth}
    >{\centering\arraybackslash}p{0.11\columnwidth}
    >{\centering\arraybackslash}p{0.14\columnwidth}
    >{\raggedright\arraybackslash}X
    @{}
}
\toprule
\textbf{Dataset}
& \makecell{\textbf{Gene}\\\textbf{set}}
& \makecell{\textbf{Overlap}\\\textbf{count}}
& \makecell{\textbf{Overlap}\\\textbf{(\%)}}
& \makecell[l]{\textbf{Overlapping}\\\textbf{genes}} \\
\midrule
\midrule

\multirow{11}{*}{\rotatebox[origin=c]{90}{\textbf{M1-EXC}}}
& GS0  & 0 & 0.00 & -- \\
& GS1  & 1 & 0.52 & Robo1 \\
& GS2  & 2 & 0.60 & Dab1; Robo1 \\
& GS3  & 2 & \textbf{14.29} & Cntn6; Dscaml1 \\
& GS4  & 0 & 0.00 & -- \\
& GS5  & 1 & 0.62 & Dab1 \\
& GS6  & 3 & 1.26 & Adcyap1; Lyn; Serpine2 \\
& GS7  & 7 & 2.67
& Cntn6; Csf1r; Dscaml1; Epha6; Ptprm; Robo1; Sema3e \\
& GS8  & 1 & 2.70 & Ntng1 \\
& GS9  & 0 & 0.00 & -- \\
& GS10 & 0 & 0.00 & -- \\
\midrule

\multirow{11}{*}{\rotatebox[origin=c]{90}{\textbf{M1-INH}}}
& GS0  & 2 & \textbf{5.71} & Epha4; Slit2 \\
& GS1  & 2 & 1.03 & Epha4; Trpc6 \\
& GS2  & 2 & 0.60 & Epha4; Trpc6 \\
& GS3  & 0 & 0.00 & -- \\
& GS4  & 0 & 0.00 & -- \\
& GS5  & 3 & 1.88 & Epha4; Pmp22; Slit2 \\
& GS6  & 4 & 1.67 & Cnr1; Ndnf; Nrg1; Tox \\
& GS7  & 5 & 1.91 & Csf1r; Edn1; Epha4; Sema5b; Slit2 \\
& GS8  & 0 & 0.00 & -- \\
& GS9  & 1 & 0.81 & Epha4 \\
& GS10 & 0 & 0.00 & -- \\
\midrule

\multirow{11}{*}{\rotatebox[origin=c]{90}{\textbf{VISp}}}
& GS0  & 1 & 2.86 & Slit2 \\
& GS1  & 2 & 1.03 & Arc; Ptprz1 \\
& GS2  & 3 & 0.90 & Arc; Bdnf; Ptprz1 \\
& GS3  & 0 & 0.00 & -- \\
& GS4  & 0 & 0.00 & -- \\
& GS5  & 4 & 2.50 & Fgf13; Ptprz1; Sema5a; Slit2 \\
& GS6  & 6 & 2.51 & Bdnf; Cnr1; Ndnf; Nrg1; Ptprz1; Serpine2 \\
& GS7  & 8 & \textbf{3.05}
& Bdnf; Csf1r; Nfib; Sema3c; Sema5a; Sema5b; Slit2; Slit3 \\
& GS8  & 0 & 0.00 & -- \\
& GS9  & 1 & 0.81 & Arc \\
& GS10 & 0 & 0.00 & -- \\
\bottomrule
\end{tabularx}
\end{table}

As shown in \Cref{tab:hvg_gobp_overlap}, the maximum overlap with any individual
GOBP gene set is only 14.29\% for M1-EXC, 5.71\% for M1-INH, and 3.05\% for
VISp, with most overlaps substantially below these maxima. This indicates that
the HVG sets and curated GOBP sets capture largely complementary
transcriptomic information. This is consistent with the gains observed when both gene-set types are jointly used for
morphology generation in the main paper and in \Cref{tab:ablation_bp_vs_hvg_appdx}.

{
\setlength{\tabcolsep}{2pt}
\renewcommand{\arraystretch}{0.92}
\begin{table*}[!t]
\raggedright\footnotesize
\caption{Biological process gene sets with their definitions and GO-defined hierarchical relationship with other gene sets. For precision, we take the GO definitions directly from the GO knowledge-base~\cite{the_gene_ontology_consortium_gene_2023}, by querying the webpage~\cite{geneontology_2025}.}\label{tab:go-morph}
\noindent\makebox[\textwidth][l]{\begin{tabular}{@{}|>{\raggedright\arraybackslash}p{0.27\textwidth}|>{\raggedright\arraybackslash}p{0.42\textwidth}|>{\raggedright\arraybackslash}p{0.25\textwidth}|@{}}
\hline
\textbf{GOBP Gene Set} & \textbf{GO Definition} & \textbf{Relationship with Other Gene Sets} \\
\hline
GS0: GOBP MOTOR NEURON AXON GUIDANCE &
``The process in which the migration of an axon growth cone of a motor neuron is directed to a specific target site in response to a combination of attractive and repulsive cues.'' &
Is a type of axon guidance GO. \\
\hline
GS1: GOBP DENDRITE MORPHOGENESIS &
``The process in which the anatomical structures of a dendrite are generated and organized.'' &
Is a part of dendrite development. \\
\hline
GS2: GOBP DENDRITE DEVELOPMENT &
``The process whose specific outcome is the progression of the dendrite over time, from its formation to the mature structure.'' &
Is a type of neuron projection development. \\
\hline
GS3: GOBP DENDRITE SELF AVOIDANCE &
``The process in which dendrites recognize and avoid contact with sister dendrites from the same cell.'' &
Is a type of neuron recognition. \\
\hline
GS4: GOBP DENDRITE ARBORIZATION &
``The process in which the anatomical structures of a dendritic tree are generated and organized into dendritic branches.'' (dendrite formation) &
Is a part of dendrite development based on the GO hierarchy, i.e., a subset of genes in dendrite development. \\
\hline
GS5: GOBP NEGATIVE REGULATION OF NEURON PROJECTION DEVELOPMENT &
``Any process that decreases the rate, frequency or extent of neuron projection development. Neuron projection development is the process whose specific outcome is the progression of a neuron projection over time, from its formation to the mature structure. A neuron projection is any process extending from a neural cell, such as axons or dendrites (collectively called neurites).'' &
Negatively regulates neuron projection development. Dendrite development is a type of neuron projection development, therefore it is negatively regulated or restricted by these genes. \\
\hline
GS6: GOBP POSITIVE REGULATION OF NEURON PROJECTION DEVELOPMENT &
``Any process that increases the rate, frequency or extent of neuron projection development. Neuron projection development is the process whose specific outcome is the progression of a neuron projection over time, from its formation to the mature structure. A neuron projection is any process extending from a neural cell, such as axons or dendrites (collectively called neurites).'' &
Positively regulates neuron projection development. \\
\hline
GS7: GOBP NEURON PROJECTION GUIDANCE &
``The process in which the migration of a neuron projection is directed to a specific target site in response to a combination of attractive and repulsive cues.'' &
A part of neuron projection development. \\
\hline
GS8: GOBP NEURON PROJECTION ARBORIZATION &
``The process in which the anatomical structures of a neuron projection are generated and organized into branches. A neuron projection is any process extending from a neural cell, such as axons or dendrites.'' &
Is a type of neuron projection morphogenesis. \\
\hline
GS9: GOBP NEURON PROJECTION ORGANIZATION &
``A process that is carried out at the cellular level which results in the assembly, arrangement of constituent parts, or disassembly of a prolongation or process extending from a neuron, e.g., an axon or a dendrite.'' &
Is a type of plasma membrane cell projection organisation. \\
\hline
GS10: GOBP NEURON PROJECTION MAINTENANCE &
``The organization process that preserves a neuron projection in a stable functional or structural state. A neuron projection is a prolongation or process extending from a nerve cell, e.g., an axon or dendrite.'' &
Is a type of neuron projection organisation. \\
\hline
\end{tabular}
}\end{table*}
}

\FloatBarrier
\section{GeneMorphGen Architecture and Computational Details} \label{appx:architecture_details}

\subsection{Computing Resources}\label{appx:compute_resources}
All experiments were conducted on a machine equipped with an Intel Core i7-10700 CPU at 2.90 GHz, an NVIDIA GeForce RTX 2080 Ti GPU with 11 GB of VRAM, and 31 GB of RAM.

\subsection{Framework Dimensionalities}\label{sec:model_dims}
We set the coordinate-embedding, hidden, attention, and latent dimensions to
$d=d_{\text{hidden}}=d_a=d_l=64$.
\noindent\textbf{Gene-expression encoder.}
The encoder contains $N_{gs}$ self-normalising networks, one for each gene set.
For gene set $i$ with $N_{i,g}$ genes, the two linear layers have weights:
\begin{equation}
    \mathbf{W}_1^{(i)} \in \mathbb{R}^{N_{i,g}\times d_a},
    \qquad
    \mathbf{W}_2^{(i)} \in \mathbb{R}^{d_a\times d_a}.
\end{equation}
Each linear layer is followed by an ELU activation and alpha dropout. The input
dimension varies with gene-set cardinality, while every gene-set
embedding has dimension $d_a$.

\noindent\textbf{Single-branch encoder.}
Consistent with the morphology encoding method, each three-dimensional branch-node
coordinate is projected by
$\mathbf{W}_{\mathrm{in}}\in\mathbb{R}^{3\times d}$ and regularised by dropout.
The projected sequence is processed by a two-layer LSTM with input dimension $d$.
Its hidden and cell states are averaged across the two layers respectively, yielding:
\begin{equation}
    \mathbf{h},\mathbf{c}\in\mathbb{R}^{d_{\text{hidden}}},
    \qquad
    \operatorname{CONCAT}(\mathbf{h},\mathbf{c})\in\mathbb{R}^{2d_{\text{hidden}}}.
\end{equation}

\paragraph{Early attention fusion.}
The query, key, and value projection weights satisfy
$\mathbf{W}_Q,\mathbf{W}_K,\mathbf{W}_V\in\mathbb{R}^{d_a\times d_a}$.
For a matrix of $N_t$ input tokens,
$\mathbf{X}\in\mathbb{R}^{N_t\times d_a}$, the projected queries, keys, and
values are therefore $\mathbf{Q},\mathbf{K},\mathbf{V}\in\mathbb{R}^{N_t\times d_a}$.
The fused attention output is passed through a 2-layer MLP for extracting intra-token feature interactions. It consists of layer normalisation, a linear layer $\mathbf{W}_1\in\mathbb{R}^{d_a\times d_a}$, GELU, dropout, followed by a second linear layer $\mathbf{W}_2\in\mathbb{R}^{d_a\times d_a}$.

\noindent\textbf{Morphology generator.}
Let $d_{\text{local}}$ and $d_{\text{global}}$ denote the dimensions of the local
and global condition embeddings, respectively. The encoder concatenates two
$2d_{\text{hidden}}$-dimensional reference-branch representations with the local and global
conditions, and maps them to the latent mean via:
\begin{equation}
    \mathbf{W}_{\text{latent}}
    \in \mathbb{R}^{(4d_{\text{hidden}}+d_{\text{local}}+d_{\text{global}})
    \times d_l} .
\end{equation}
In the decoder, the two state projections for branch-pair representations satisfy:
\begin{equation}
    \mathbf{W}_{\text{state1}},\mathbf{W}_{\text{state2}}
    \in \mathbb{R}^{(d_l+d_{\text{local}}+d_{\text{global}})
    \times 2d_{\text{hidden}}}.
\end{equation}
The initial 3D coordinate seed for branch point generation is projected by
$\mathbf{W}'_{\text{in}}\in\mathbb{R}^{3\times d}$ before entering the two-layer
LSTM\@. Its $3d_{\text{hidden}}$-dimensional output comprises
$\mathbf{y}_{t+1}'^{(i)}$, $\mathbf{h}_{t+1}'^{(i)}$, and
$\mathbf{c}_{t+1}'^{(i)}$, each in $\mathbb{R}^{d_{\text{hidden}}}$.
Finally, $\mathbf{W}_{\text{out}}\in\mathbb{R}^{d_{\text{hidden}}\times 3}$ maps
each predicted coordinate representation to three-dimensional space.

\section{Dataset Details}\label{appx:dataset_details}
\subsection{Dataset Inclusion Criteria and Rationale for VPM/RGC Omission}
Our work aims to explore the relationship of morphology and gene expression profile for single neurons. Thus, multimodal Patch-seq datasets mentioned in the main paper are utilised. In the MorphGrower baseline paper~\cite{yang_morphgrower_2024}, two additional datasets VPM and RGC are evaluated. We omit them in our experiments as they lack transcriptomic measurements for paired input, and therefore, do not satisfy the experimental requirements.

\subsection{Dataset Composition and Split Statistics}
We present the dataset statistics used for training and evaluation in \Cref{tab:dataset_split_statistics}. 
\begin{table}[!h]

\centering
\small
\setlength{\tabcolsep}{8pt}
\renewcommand{\arraystretch}{1.15}
\caption{\textbf{Dataset split statistics.} Neuron counts for each dataset, including total neurons and corresponding train/test partitions used for training and evaluation.}
\label{tab:dataset_split_statistics}
\begin{tabularx}{\linewidth}{@{}YYYY@{}}
\toprule
Split & M1-EXC & M1-INH & VISp \\
\midrule
\midrule
Total & 273 & 371 & 574 \\
Train & 231 & 314 & 401 \\
Test & 42 & 57 & 173 \\
\bottomrule
\end{tabularx}
\end{table}

\subsection{Train-Test Distribution Alignment}
\begin{figure}[!t]
\centering
    \includegraphics[
        width=\linewidth,
        height=0.60\textheight,
        keepaspectratio
    ]{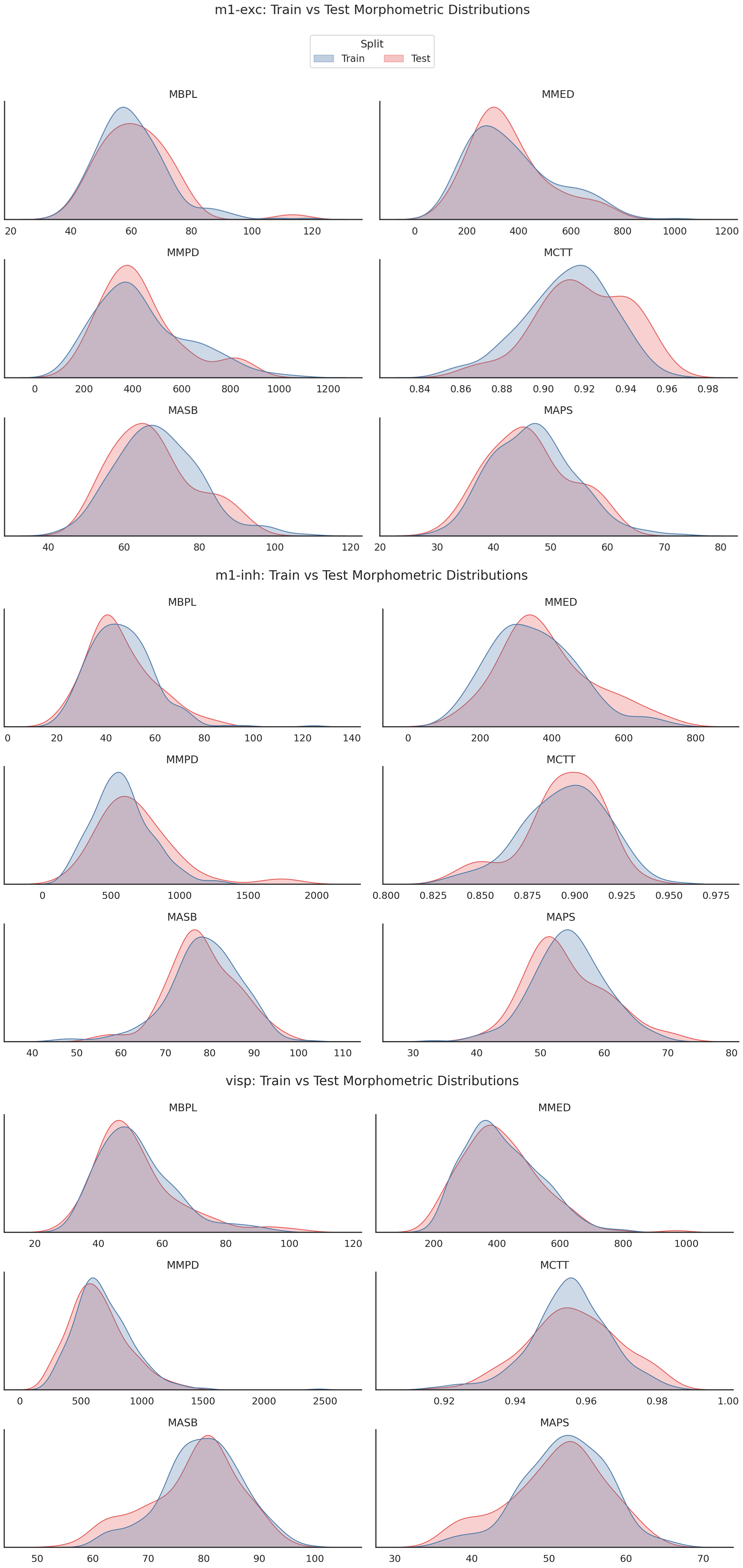}

\caption{\textbf{Train--test distribution KDE plots across the three datasets.}
Blue indicates the training split and red indicates the test split. Within each
dataset, the morphometrics are ordered from left to right and top to bottom as
MBPL, MMED, MMPD, MCTT, MASB, and MAPS.}
\label{fig:train_test_kde_plots}
\end{figure}

Although the test sets in \Cref{tab:dataset_split_statistics} are small due to limited availability of large-scale Patch-seq datasets, their morphometric distributional differences from the training set (measured by KL divergence in \Cref{tab:train_test_kl_divergence} and visualised in \Cref{fig:train_test_kde_plots}) are moderately small. This indicates that the test sets are representative of the underlying data distribution, yet with variations to support evaluation on unseen cases.

\begin{table}[!t]
\centering
\small
\setlength{\tabcolsep}{4pt}
\renewcommand{\arraystretch}{1.15}
\caption{\textbf{Train--test distribution alignment measured by KL divergence.} Lower score indicates closer alignment.}
\label{tab:train_test_kl_divergence}

\begin{tabularx}{\linewidth}{@{}lcccccc@{}}
\toprule
Dataset
& \makecell{MBPL\\(KL) $\downarrow$}
& \makecell{MMED\\(KL) $\downarrow$}
& \makecell{MMPD\\(KL) $\downarrow$}
& \makecell{MCTT\\(KL) $\downarrow$}
& \makecell{MASB\\(KL) $\downarrow$}
& \makecell{MAPS\\(KL) $\downarrow$} \\
\midrule
\midrule
M1-EXC
& 0.0621 & 0.0215 & 0.0318 & 0.0699 & 0.0489 & 0.0326 \\
M1-INH
& 0.0404 & 0.0453 & 0.0764 & 0.0285 & 0.0285 & 0.0419 \\
VISp
& 0.0138 & 0.0072 & 0.0227 & 0.0431 & 0.0369 & 0.0311 \\
\bottomrule
\end{tabularx}
\end{table}

\begin{table*}[!t]
\centering
\caption{\textbf{Raw morphometric mean $\pm$ SEM across held-out test neurons for main paper methods.}
For each method and morphometric, we report mean $\pm$ SEM over held-out test neurons for the raw morphometric values, quantifying variability in the average morphometric results underlying the absolute \% differences reported in the main paper morphometric results. Closer alignment with the reference mean indicates greater reconstruction fidelity. \textcolor{red}{Red} and \textcolor{blue}{blue} preserve the same best and second-best rankings as the main table.}

\resizebox{\linewidth}{!}{
\begin{tabular}{c l c c c c c c}
\toprule
Dataset & Method
& \makecell{MBPL ($\mu$m)}
& \makecell{MMED ($\mu$m)}
& \makecell{MMPD ($\mu$m)}
& \makecell{MCTT (\%)}
& \makecell{MASB (°)}
& \makecell{MAPS (°)} \\
\midrule
\addlinespace[1pt]
\midrule

\multirow{5}{*}{\rotatebox[origin=c]{90}{M1-EXC}}
& Reference
& 61.686$\pm$1.914
& 362.835$\pm$22.592
& 433.078$\pm$25.378
& 0.919$\pm$0.003
& 67.774$\pm$1.648
& 46.298$\pm$1.099 \\

& TREES
& 6.158$\pm$0.063
& 176.480$\pm$9.347
& 258.707$\pm$13.612
& 0.950$\pm$0.001
& 80.170$\pm$0.284
& 61.213$\pm$0.173 \\

& MorphVAE
& 51.452$\pm$3.074
& 188.035$\pm$18.224
& 198.831$\pm$18.412
& 0.977$\pm$0.003
& -- & -- \\

& MorphGrower
& \textcolor{red}{64.680$\pm$2.053}
& \textcolor{blue}{347.552$\pm$22.047}
& \textcolor{blue}{399.821$\pm$24.117}
& \textcolor{blue}{0.927$\pm$0.002}
& \textcolor{blue}{64.824$\pm$1.737}
& \textcolor{blue}{45.564$\pm$1.146} \\

& \textbf{GeneMorphGen (Ours)}
& \textcolor{blue}{66.889$\pm$2.053}
& \textcolor{red}{373.429$\pm$23.435}
& \textcolor{red}{425.807$\pm$25.663}
& \textcolor{red}{0.924$\pm$0.002}
& \textcolor{red}{65.878$\pm$1.538}
& \textcolor{red}{46.102$\pm$1.126} \\

\midrule

\multirow{5}{*}{\rotatebox[origin=c]{90}{M1-INH}}
& Reference
& 45.822$\pm$1.755
& 386.169$\pm$17.061
& 685.755$\pm$38.909
& 0.893$\pm$0.003
& 78.334$\pm$1.018
& 54.072$\pm$0.825 \\

& TREES
& 5.698$\pm$0.048
& 292.949$\pm$11.739
& 418.094$\pm$18.592
& 0.949$\pm$0.000
& \textcolor{blue}{79.472$\pm$0.218}
& 60.230$\pm$0.168 \\

& MorphVAE
& 55.779$\pm$12.498
& 60.243$\pm$13.775
& 71.996$\pm$17.392
& 0.924$\pm$0.066
& -- & -- \\

& MorphGrower
& \textcolor{blue}{42.945$\pm$1.714}
& \textcolor{blue}{360.907$\pm$14.741}
& \textcolor{blue}{601.697$\pm$31.955}
& \textcolor{blue}{0.906$\pm$0.002}
& 77.060$\pm$1.042
& \textcolor{blue}{55.376$\pm$0.890} \\

& \textbf{GeneMorphGen (Ours)}
& \textcolor{red}{44.461$\pm$1.806}
& \textcolor{red}{373.233$\pm$16.521}
& \textcolor{red}{630.243$\pm$33.637}
& \textcolor{red}{0.893$\pm$0.003}
& \textcolor{red}{77.791$\pm$1.056}
& \textcolor{red}{54.822$\pm$0.895} \\

\midrule

\multirow{5}{*}{\rotatebox[origin=c]{90}{VISp}}
& Reference
& 51.838$\pm$1.008
& 412.820$\pm$9.281
& 643.314$\pm$17.420
& 0.956$\pm$0.001
& 78.089$\pm$0.618
& 50.924$\pm$0.479 \\

& TREES
& 6.257$\pm$0.028
& 287.297$\pm$6.197
& 428.233$\pm$10.212
& 0.948$\pm$0.000
& 79.857$\pm$0.080
& 60.778$\pm$0.066 \\

& MorphVAE
& 54.220$\pm$1.204
& 219.169$\pm$6.669
& 261.979$\pm$7.027
& \textcolor{red}{0.961$\pm$0.002}
& -- & -- \\

& MorphGrower
& \textcolor{blue}{49.506$\pm$0.964}
& \textcolor{blue}{383.516$\pm$8.445}
& \textcolor{blue}{589.543$\pm$15.604}
& \textcolor{blue}{0.934$\pm$0.001}
& \textcolor{blue}{76.808$\pm$0.654}
& \textcolor{blue}{53.820$\pm$0.482} \\

& \textbf{GeneMorphGen (Ours)}
& \textcolor{red}{50.772$\pm$0.955}
& \textcolor{red}{399.217$\pm$8.882}
& \textcolor{red}{614.985$\pm$16.090}
& 0.931$\pm$0.001
& \textcolor{red}{78.103$\pm$0.649}
& \textcolor{red}{53.683$\pm$0.490} \\

\bottomrule
\end{tabular}
}
\label{tab:morphmetric_results_mean_sem}
\end{table*}

\section{Additional Experiments and Results}\label{appx:add_exps}

\subsection{Error Bar Statistics for Main Paper Results}\label{appx:error_bar}

For each method and morphometric, we report mean $\pm$ SEM across held-out test neurons for the raw morphometric values, quantifying variability in the reported average morphometric results (\Cref{tab:morphmetric_results_mean_sem}). Specifically, given results $\{x_i\}_{i=1}^{n}$ across $n$ held-out test neurons for a morphometric, we first compute the sample standard deviation:
\[
s = \sqrt{\frac{1}{n-1}\sum_{i=1}^{n}(x_i-\bar{x})^2},
\]
where $\bar{x}$ denotes the sample mean. We then calculate the standard error of the mean (SEM) as:
\[
\mathrm{SEM} = \frac{s}{\sqrt{n}}.
\]
The mean morphometric values are subsequently aggregated into the absolute percentage differences from the corresponding real reference neuron averages, as reported in the main paper morphometric results.

Across datasets, the reported SEM error bars in \Cref{tab:morphmetric_results_mean_sem} are generally small relative to the corresponding mean morphometric values, indicating that dataset-level averages provide stable summaries of held-out neuron populations rather than being driven by a small number of outlier samples. Moreover, GeneMorphGen typically exhibits variability magnitudes comparable to real biological reference neurons across key morphometrics, suggesting that its reconstructed populations preserve sample-level structural consistency while improving average fidelity.

\subsection{Extended Main Paper Ablation Results}\label{appx:main_ablation}
\Cref{tab:ablation_modality_inclusion_appdx,tab:ablation_early_fusion_token_participation_appdx,tab:ablation_bp_vs_hvg_appdx,tab:ablation_attention} present ablation results on the M1-INH and VISp datasets, which are jointly discussed with the M1-EXC dataset in the main paper ablation section.

\begin{table}[!h]
\centering
\captionsetup{skip=3pt}
\caption{\textbf{Ablation on input modality inclusion for M1-INH and VISp datasets.}
We ablate the presence of transcriptomic (G.E.) and local-morphology conditions (G.M.). \textcolor{red}{Red} and \textcolor{blue}{blue} indicate best and second-best performance. Our default configuration is highlighted in orange.}
\label{tab:ablation_modality_inclusion_appdx}

\footnotesize
\setlength{\tabcolsep}{0.8pt}
\renewcommand{\arraystretch}{1.10}
{\begin{tabularx}{\columnwidth}{@{}ccc*{6}{>{\centering\arraybackslash}X}@{}}
\toprule
Dataset & G.E. & G.M.
& MBPL$\downarrow$ & MMED$\downarrow$
& MMPD$\downarrow$ & MCTT$\downarrow$
& MASB$\downarrow$ & MAPS$\downarrow$ \\
\midrule
\midrule
\multirow{4}{*}[-2pt]{\rotatebox[origin=c]{90}{M1-INH}}
& \xmark & \xmark & 545.847 & 1034.821 & 837.987 & 25.330 & 9.536 & 2.438 \\
& \cmark & \xmark & 331.292 & 401.121 & 770.193 & 37.017 & 16.963 & \textcolor{red}{1.092} \\
& \xmark & \cmark & \textcolor{blue}{5.366} & \textcolor{blue}{5.725} & \textcolor{blue}{12.776}
& \textcolor{blue}{0.657} & \textcolor{blue}{0.935} & 3.494 \\
& \multicolumn{1}{>{\columncolor{orange!10}}c}{\cmark}
& \multicolumn{1}{>{\columncolor{orange!10}}c}{\cmark}
& \multicolumn{1}{>{\columncolor{orange!10}}c}{\textcolor{red}{2.972}}
& \multicolumn{1}{>{\columncolor{orange!10}}c}{\textcolor{red}{3.350}}
& \multicolumn{1}{>{\columncolor{orange!10}}c}{\textcolor{red}{8.095}}
& \multicolumn{1}{>{\columncolor{orange!10}}c}{\textcolor{red}{0.084}}
& \multicolumn{1}{>{\columncolor{orange!10}}c}{\textcolor{red}{0.693}}
& \multicolumn{1}{>{\columncolor{orange!10}}c}{\textcolor{blue}{1.388}} \\
\midrule
\multirow{4}{*}[-2pt]{\rotatebox[origin=c]{90}{VISp}}
& \xmark & \xmark & 415.943 & 555.354 & 714.456 & 30.132 & 11.224 & 27.668 \\
& \cmark & \xmark & 109.962 & 196.513 & 127.954 & 23.159 & 12.136 & \textcolor{red}{3.657} \\
& \xmark & \cmark & \textcolor{blue}{2.542} & \textcolor{red}{2.823} & \textcolor{blue}{8.136}
& \textcolor{red}{1.368} & \textcolor{blue}{0.683} & 6.632 \\
& \multicolumn{1}{>{\columncolor{orange!10}}c}{\cmark}
& \multicolumn{1}{>{\columncolor{orange!10}}c}{\cmark}
& \multicolumn{1}{>{\columncolor{orange!10}}c}{\textcolor{red}{2.057}}
& \multicolumn{1}{>{\columncolor{orange!10}}c}{\textcolor{blue}{3.295}}
& \multicolumn{1}{>{\columncolor{orange!10}}c}{\textcolor{red}{4.404}}
& \multicolumn{1}{>{\columncolor{orange!10}}c}{\textcolor{blue}{2.641}}
& \multicolumn{1}{>{\columncolor{orange!10}}c}{\textcolor{red}{0.018}}
& \multicolumn{1}{>{\columncolor{orange!10}}c}{\textcolor{blue}{5.418}} \\
\bottomrule
\end{tabularx}}
\end{table}
\vspace{-5pt}

\begin{table}[!h]
\centering
\captionsetup{skip=3pt}
\caption{\textbf{Ablation on local-morphology token participation in early attention fusion for M1-INH and VISp datasets.}
We toggle whether local-morphology tokens (G.M.) are included in the early attention fusion block. \textcolor{red}{Red} indicates best results. }
\label{tab:ablation_early_fusion_token_participation_appdx}

\footnotesize
\setlength{\tabcolsep}{1pt}
\renewcommand{\arraystretch}{1.10}

{\begin{tabularx}{\columnwidth}{@{}l*{7}{>{\centering\arraybackslash}X}@{}}

\toprule
Dataset & G.M.
& MBPL$\downarrow$ & MMED$\downarrow$
& MMPD$\downarrow$ & MCTT$\downarrow$
& MASB$\downarrow$ & MAPS$\downarrow$ \\
\midrule
\midrule
\multirow{2}{*}{M1-INH}
& \multicolumn{1}{>{\columncolor{orange!10}}c}{\xmark}
& \multicolumn{1}{>{\columncolor{orange!10}}c}{2.972}
& \multicolumn{1}{>{\columncolor{orange!10}}c}{3.350}
& \multicolumn{1}{>{\columncolor{orange!10}}c}{\textcolor{red}{8.095}}
& \multicolumn{1}{>{\columncolor{orange!10}}c}{\textcolor{red}{0.084}}
& \multicolumn{1}{>{\columncolor{orange!10}}c}{0.693}
& \multicolumn{1}{>{\columncolor{orange!10}}c}{\textcolor{red}{1.388}} \\
& \cmark & \textcolor{red}{1.764} & \textcolor{red}{2.991} & 8.200
& 1.151 & \textcolor{red}{0.330} & 1.829 \\
\midrule
\multirow{2}{*}{VISp}
& \multicolumn{1}{>{\columncolor{orange!10}}c}{\xmark}
& \multicolumn{1}{>{\columncolor{orange!10}}c}{2.057}
& \multicolumn{1}{>{\columncolor{orange!10}}c}{\textcolor{red}{3.295}}
& \multicolumn{1}{>{\columncolor{orange!10}}c}{\textcolor{red}{4.404}}
& \multicolumn{1}{>{\columncolor{orange!10}}c}{2.641}
& \multicolumn{1}{>{\columncolor{orange!10}}c}{\textcolor{red}{0.018}}
& \multicolumn{1}{>{\columncolor{orange!10}}c}{5.418} \\
& \cmark & \textcolor{red}{1.509} & 3.661 & 4.537
& \textcolor{red}{0.816} & 0.382 & \textcolor{red}{4.736} \\
\bottomrule
\end{tabularx}}
\end{table}

\begin{table}[!h]
\centering
\captionsetup{skip=3pt}
\caption{\textbf{Ablation on gene-set type for M1-INH and VISp datasets.}
We ablate using GOBP (BP) gene sets versus highly variable genes (HVG). \textcolor{red}{Red} and \textcolor{blue}{blue} indicate best and second-best performance.}
\label{tab:ablation_bp_vs_hvg_appdx}

\footnotesize
\setlength{\tabcolsep}{0.8pt}
\renewcommand{\arraystretch}{1.10}

{
\begin{tabularx}{\columnwidth}{@{}lcc*{6}{>{\centering\arraybackslash}X}@{}}

\toprule
Dataset & BP & HVG
& MBPL$\downarrow$ & MMED$\downarrow$
& MMPD$\downarrow$ & MCTT$\downarrow$
& MASB$\downarrow$ & MAPS$\downarrow$ \\
\midrule
\midrule
\multirow{3}{*}{M1-INH}
& \cmark & \xmark & \textcolor{blue}{2.238} & \textcolor{red}{2.439} & \textcolor{blue}{9.096}
& \textcolor{blue}{1.107} & 1.586 & \textcolor{red}{1.038} \\
& \xmark & \cmark & \textcolor{red}{1.871} & 3.657 & 9.226
& 1.347 & \textcolor{blue}{1.286} & 1.823 \\
& \multicolumn{1}{>{\columncolor{orange!10}}c}{\cmark}
& \multicolumn{1}{>{\columncolor{orange!10}}c}{\cmark}
& \multicolumn{1}{>{\columncolor{orange!10}}c}{2.972}
& \multicolumn{1}{>{\columncolor{orange!10}}c}{\textcolor{blue}{3.350}}
& \multicolumn{1}{>{\columncolor{orange!10}}c}{\textcolor{red}{8.095}}
& \multicolumn{1}{>{\columncolor{orange!10}}c}{\textcolor{red}{0.084}}
& \multicolumn{1}{>{\columncolor{orange!10}}c}{\textcolor{red}{0.693}}
& \multicolumn{1}{>{\columncolor{orange!10}}c}{\textcolor{blue}{1.388}} \\
\midrule
\multirow{3}{*}{VISp}
& \cmark & \xmark & 2.204 & 6.505 & \textcolor{blue}{5.137}
& 3.171 & 0.801 & \textcolor{red}{5.365} \\
& \xmark & \cmark & \textcolor{red}{1.942} & \textcolor{blue}{5.347} & 5.283
& \textcolor{red}{2.490} & \textcolor{blue}{0.167} & 6.629 \\
& \multicolumn{1}{>{\columncolor{orange!10}}c}{\cmark}
& \multicolumn{1}{>{\columncolor{orange!10}}c}{\cmark}
& \multicolumn{1}{>{\columncolor{orange!10}}c}{\textcolor{blue}{2.057}}
& \multicolumn{1}{>{\columncolor{orange!10}}c}{\textcolor{red}{3.295}}
& \multicolumn{1}{>{\columncolor{orange!10}}c}{\textcolor{red}{4.404}}
& \multicolumn{1}{>{\columncolor{orange!10}}c}{\textcolor{blue}{2.641}}
& \multicolumn{1}{>{\columncolor{orange!10}}c}{\textcolor{red}{0.018}}
& \multicolumn{1}{>{\columncolor{orange!10}}c}{\textcolor{blue}{5.418}} \\
\bottomrule
\end{tabularx}}

\end{table}

\begin{table}[!ht]
\centering
\captionsetup{skip=3pt}
\caption{\textbf{Ablation on early attention fusion module for M1-INH and VISp datasets.}
\textcolor{red}{Red} indicates best results.}
\label{tab:ablation_attention}

\footnotesize
\setlength{\tabcolsep}{1pt}
\renewcommand{\arraystretch}{1.10}
{\begin{tabularx}{\columnwidth}{@{}ll*{6}{>{\centering\arraybackslash}X}@{}}

\toprule
Dataset & Method
& MBPL$\downarrow$ & MMED$\downarrow$
& MMPD$\downarrow$ & MCTT$\downarrow$
& MASB$\downarrow$ & MAPS$\downarrow$ \\
\midrule
\midrule
\multirow{2}{*}{M1-INH}
& Mean pool & 3.387 & 5.482 & 8.224 & \textcolor{red}{0.029} & 0.726 & 2.638 \\
& \multicolumn{1}{>{\columncolor{orange!10}}l}{\textbf{Attention}}
& \multicolumn{1}{>{\columncolor{orange!10}}c}{\textcolor{red}{2.972}}
& \multicolumn{1}{>{\columncolor{orange!10}}c}{\textcolor{red}{3.350}}
& \multicolumn{1}{>{\columncolor{orange!10}}c}{\textcolor{red}{8.095}}
& \multicolumn{1}{>{\columncolor{orange!10}}c}{0.084}
& \multicolumn{1}{>{\columncolor{orange!10}}c}{\textcolor{red}{0.693}}
& \multicolumn{1}{>{\columncolor{orange!10}}c}{\textcolor{red}{1.388}} \\
\midrule
\multirow{2}{*}{VISp}
& Mean pool & 5.967 & 5.342 & 7.559 & \textcolor{red}{2.593} & 0.559 & 5.688 \\
& \multicolumn{1}{>{\columncolor{orange!10}}l}{\textbf{Attention}}
& \multicolumn{1}{>{\columncolor{orange!10}}c}{\textcolor{red}{2.057}}
& \multicolumn{1}{>{\columncolor{orange!10}}c}{\textcolor{red}{3.295}}
& \multicolumn{1}{>{\columncolor{orange!10}}c}{\textcolor{red}{4.404}}
& \multicolumn{1}{>{\columncolor{orange!10}}c}{2.641}
& \multicolumn{1}{>{\columncolor{orange!10}}c}{\textcolor{red}{0.018}}
& \multicolumn{1}{>{\columncolor{orange!10}}c}{\textcolor{red}{5.418}} \\
\bottomrule
\end{tabularx}}
\end{table}

\begin{table}[!h]

\centering
\caption{\textbf{Further ablation of neuron-level conditioning sources on M1-EXC.}
We denote local morphology, global morphology, and transcriptomic conditioning as L, G, and T, respectively.
All values are absolute \% differences from reference morphometrics. \textcolor{red}{Red} and \textcolor{blue}{blue} indicate best and second-best performance.}
\label{tab:all_condition_ablation}

\footnotesize
\setlength{\tabcolsep}{1.2pt}

{\begin{tabularx}{\columnwidth}{@{}l*{6}{>{\centering\arraybackslash}X}@{}}
\toprule
Method
& MBPL$\downarrow$ & MMED$\downarrow$
& MMPD$\downarrow$ & MCTT$\downarrow$
& MASB$\downarrow$ & MAPS$\downarrow$ \\
\midrule
\midrule
\makecell[l]{MorphGrower\\[-1pt]{\scriptsize (L + G)}}
& \textcolor{red}{4.854} & \textcolor{blue}{4.212} & \textcolor{blue}{7.679}
& \textcolor{blue}{0.815} & \textcolor{blue}{4.353} & 1.585 \\
\rowcolor{orange!10}
\makecell[l]{\textbf{GeneMorphGen}\\[-1pt]{\scriptsize \textbf{(L + T)}}}
& 8.435 & \textcolor{red}{2.920} & \textcolor{red}{1.679}
& \textcolor{red}{0.495} & \textcolor{red}{2.798} & \textcolor{blue}{0.422} \\
\makecell[l]{All conditions\\[-1pt]{\scriptsize (L + T + G)}}
& \textcolor{blue}{5.013} & 7.458 & 11.739
& 1.227 & 5.082 & \textcolor{red}{0.276} \\
\bottomrule
\end{tabularx}
\vspace{-8pt}

}
\end{table}

\subsection{Further Comparison of Global Morphology and Transcriptomic Conditioning}
\label{appx:global_vs_transcriptomic_conditioning}

To further examine whether transcriptomic conditioning captures morphology-relevant neuron-level context, we compare it against the explicit global morphology conditioning used by MorphGrower. Both MorphGrower and GeneMorphGen utilise the same local ancestral branch-path context, while differing in their source of neuron-level conditioning. As shown in \Cref{tab:all_condition_ablation}, GeneMorphGen (local morphology + transcriptomics) consistently achieves higher synthesis fidelity than MorphGrower (local + global morphology), reiterating that transcriptomic conditioning provides a more informative source of neuron-level morphological context than MorphGrower's global morphology embedding. We further evaluate a model variant on the M1-EXC dataset by injecting MorphGrower's global morphology representation into GeneMorphGen. The result in \Cref{tab:all_condition_ablation} suggests that adding the global morphology embedding provides limited additional information once transcriptomic context is available and may instead interfere with the more informative transcriptomic signal. Together, these results further support the effectiveness of transcriptomic conditioning in capturing neuron-level morphological context.

\subsection{Preliminary Investigation: Inference-Time Computational Overhead of Multimodal Conditioning}

To gauge the computational trade-off introduced by multimodal conditioning at inference time, we conduct an investigation on the M1-EXC dataset. As shown in \Cref{tab:comp_overhead_m1-exc}, our multimodal integration method requires minimal increase in GPU memory uptake (2.8\%) to achieve greater generation fidelity in the main paper morphometric results. While there is a trade-off with per-neuron generation time, it is still within a reasonable range for real-time generation. These qualities constitute our method as a feasible component for downstream user-facing neuroscience applications.

\begin{table}[!ht]

\centering
\captionsetup{skip=3pt}
\caption{\textbf{Inference-time computational overhead on M1-EXC.}}
\label{tab:comp_overhead_m1-exc}
\footnotesize
\setlength{\tabcolsep}{3pt}
\renewcommand{\arraystretch}{1.15}

{
\begin{tabularx}{\columnwidth}{@{}l*{3}{>{\centering\arraybackslash}X}@{}}
\toprule
Method
& \makecell[c]{Time per\\neuron (s)}
& \makecell[c]{Peak GPU\\memory (MB)}
& \makecell[c]{Parameter\\count} \\
\midrule
\midrule

Unimodal baseline
& 0.9746
& 51.8164
& 429,837 \\

\rowcolor{orange!10}
\textbf{Multimodal (Ours)}
& 4.2198
& 53.2568
& 614,285 \\
\bottomrule
\end{tabularx}}
\end{table}

\subsection{Preliminary Investigation: Gene Expression versus Cell-Type Label Conditioning}

Neurons within the same transcriptomic cell type can still exhibit substantial morphological variability, particularly in fine-grained geometric structure~\cite{scala_phenotypic_2021}, suggesting that coarse cell-type labels alone may be insufficient to constrain detailed morphology generation. We therefore hypothesise that richer gene expression profiles provide more informative conditioning than categorical cell-type identity alone. We test this on the M1-EXC dataset by replacing gene expression with one-hot cell-type labels. \Cref{tab:gene_vs_celltype_m1exc} shows that our gene expression–based representation outperforms this coarser alternative across the majority of the morphometrics.

\begin{table}[!h]

\centering
\caption{\textbf{Gene expression versus cell-type label conditioning on the M1-EXC dataset.} Our model with default configuration is highlighted in orange. All results are reported in absolute \% difference. Best results are in \textcolor{red}{red}.}
\label{tab:gene_vs_celltype_m1exc}
\vspace{-5pt}
\footnotesize
\setlength{\tabcolsep}{1.5pt}
\renewcommand{\arraystretch}{1.12}

{\begin{tabularx}{\columnwidth}{@{}l*{6}{>{\centering\arraybackslash}X}@{}}
\toprule
Method
& MBPL$\downarrow$ & MMED$\downarrow$
& MMPD$\downarrow$ & MCTT$\downarrow$
& MASB$\downarrow$ & MAPS$\downarrow$ \\
\midrule
\midrule
Cell-type & \textcolor{red}{5.075} & 7.286 & 10.818 & 0.872 & \textcolor{red}{2.658} & 0.916 \\
\rowcolor{orange!10}
\textbf{Ours} & 8.435 & \textcolor{red}{2.920} & \textcolor{red}{1.679}
& \textcolor{red}{0.495} & 2.798 & \textcolor{red}{0.422} \\
\bottomrule

\end{tabularx}}
\end{table}

\raggedbottom

\newpage
\subsection{Case Study: Cross-Brain-Region Adaptation and Transferability}
We investigate the transferability of our model by simulating adaptation from the primary visual cortex (VISp) to primary motor cortex neurons (M1-EXC) in the absence of transcriptomic information. Specifically, we remove the gene expression encoder from a VISp-pretrained multimodal GeneMorphGen model and fine-tune the remaining weights on M1-EXC neurons. As shown in \Cref{tab:cross_region_visp_m1exc}, the fine-tuned model consistently outperforms morphology-only baselines, indicating the potential generalisability of our multimodal (PT+FT) approach to related brain regions without paired data.

\begin{table}[!ht]

\centering
\caption{\textbf{Case study on cross-brain-region adaptation from VISp to M1-EXC without transcriptomic input.} ``Multimodal (PT+FT)'': a VISp-pre-trained multimodal GeneMorphGen model fine-tuned on morphology-only M1-EXC data. \textcolor{red}{Red}/\textcolor{blue}{blue} indicate best/second-best results.}
\label{tab:cross_region_visp_m1exc}

\footnotesize
\setlength{\tabcolsep}{1.2pt}
\renewcommand{\arraystretch}{1.12}

{\begin{tabularx}{\columnwidth}{@{}l*{6}{>{\centering\arraybackslash}X}@{}}
\toprule
Method
& MBPL$\downarrow$ & MMED$\downarrow$
& MMPD$\downarrow$ & MCTT$\downarrow$
& MASB$\downarrow$ & MAPS$\downarrow$ \\
\midrule
\midrule
Reference & 0.000 & 0.000 & 0.000 & 0.000 & 0.000 & 0.000 \\
MorphVAE & 16.591 & 48.176 & 54.089 & 6.219 & --- & --- \\
MorphGrower & \textcolor{red}{4.854} & \textcolor{blue}{4.212} & \textcolor{blue}{7.679}
& \textcolor{blue}{0.815} & \textcolor{blue}{4.353} & \textcolor{blue}{1.585} \\
\rowcolor{orange!10}
\shortstack[l]{\textbf{Multimodal}\\[-1pt]{\scriptsize \textbf{(PT+FT)}}}
& \textcolor{blue}{5.432} & \textcolor{red}{4.081} & \textcolor{red}{7.095}
& \textcolor{red}{0.655} & \textcolor{red}{4.106} & \textcolor{red}{0.866} \\
\bottomrule
\end{tabularx}}
\end{table}

\section{Additional Interpretability Study}\label{sec:appendix_interpretability}

\subsection{Additional Analyses}\label{sec:heatmap_morph_vis}

\begin{figure}[!t]
\centering
\arxivfigure[width=\linewidth]{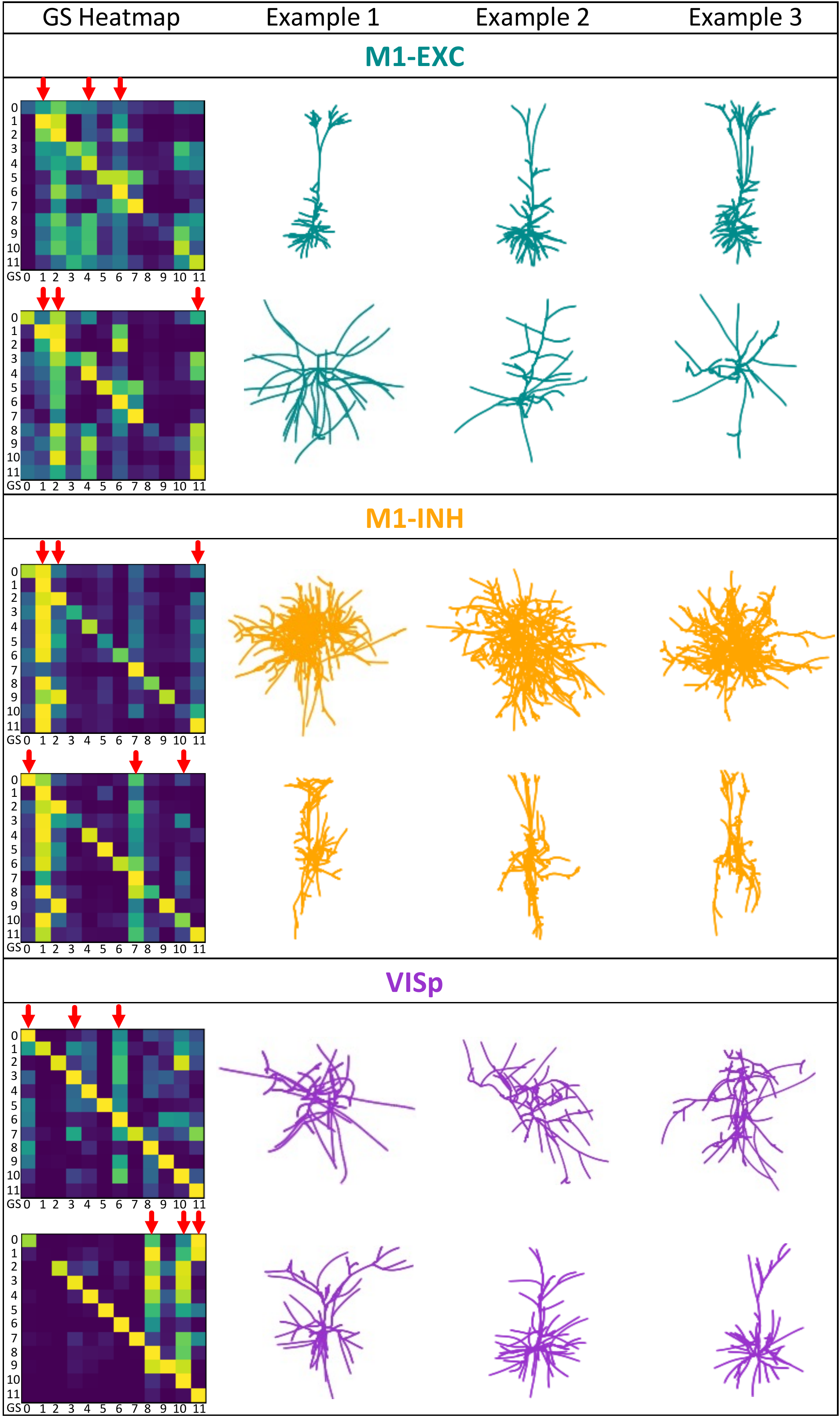}
\caption{\textbf{Dataset-level multimodal visualisation:} Additional examples of average gene-set attention matrix heatmaps with morphologically similar neurons reveal cross-modal relationships. Red arrows indicate biologically significant gene sets within the top five highly attended gene sets. Full names for the GS labels in the heatmap can be found in \Cref{tab:gobp-list}.}
\label{fig:interpret_vis_appdx}
\end{figure}

Here we present interpretability analyses for additional morphological clusters, which form the second row of each dataset in \Cref{fig:interpret_vis_appdx}. A stellate excitatory neuron cluster from the M1-EXC dataset exhibits sparse dendritic branching with a mild vertical bias rather than a perfectly radial organisation. This morphology aligns with strong model attention to dendrite regulation–related gene sets GS1 (dendrite morphogenesis), GS2 (dendrite development), and the HVG-derived GS11. GS1 includes SEMA3A, a key regulator of neuronal polarisation; reduced SEMA3A signalling has been shown to prevent the transition from multipolar to bipolar morphologies, resulting in stellate-like dendritic structures~\cite{shelly_semaphorin3a_2011}. The HVG-derived GS11 contains ROBO1, which regulates dendritic growth and spatial patterning by enforcing even arbor distribution and supporting elongated branches in non-pyramidal cells, including stellate neurons~\cite{whitford_regulation_2002}. GS2 further includes ARHGAP33 and CFL1, whose signalling axis has been shown to constrain dendritic complexity: down-regulation of ARHGAP33 deactivates CFL1-encoded cofilin, leading to oversimplified dendritic arbors and sparse branching patterns in cortical neurons~\cite{rosario_neocortical_2012}.

\begin{figure*}[!t]
\centering
\arxivfigure[width=0.85\linewidth]{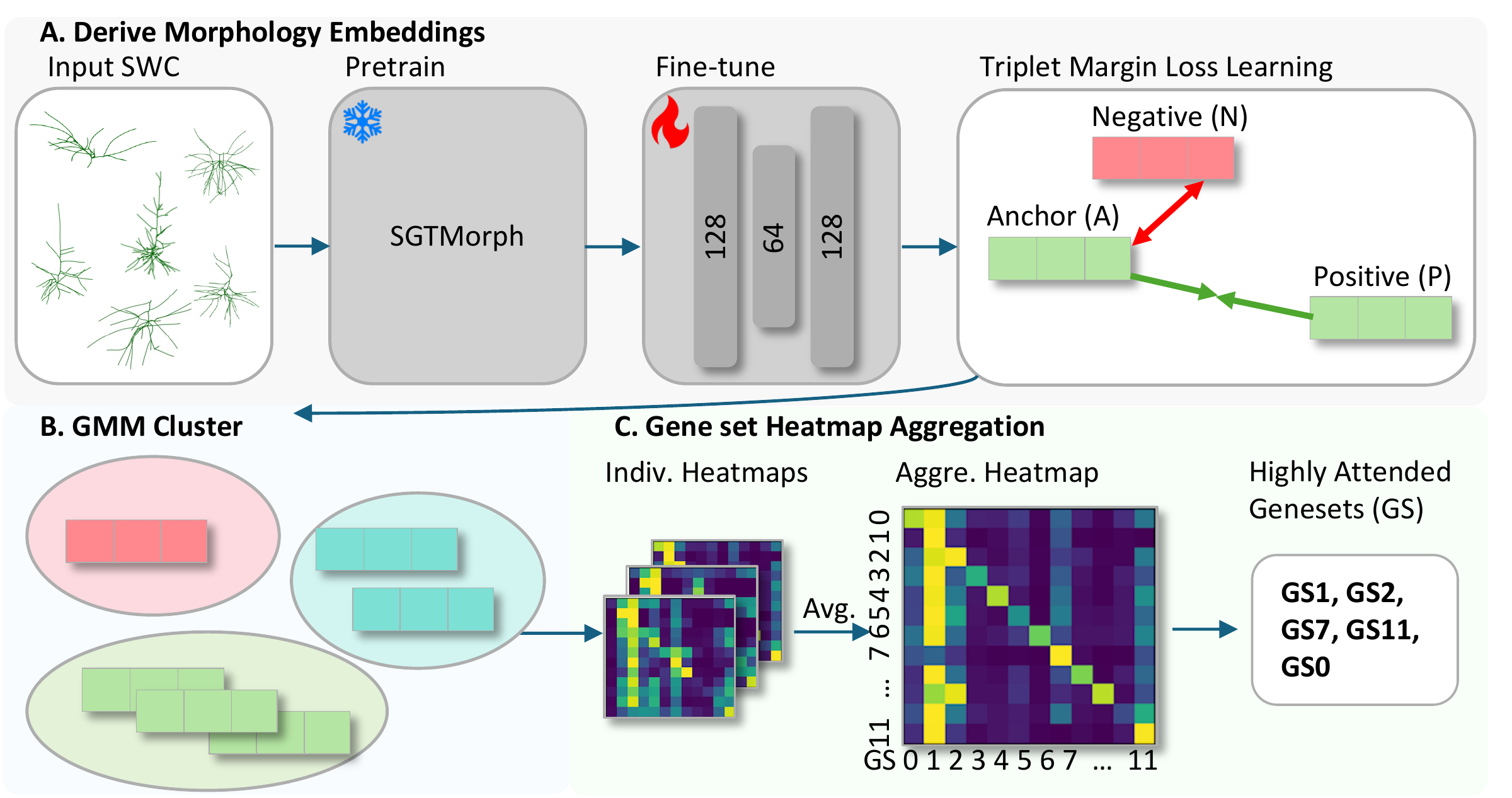}
\caption{\textbf{Morphology-aware clustering for aggregated gene-set heatmap visualisation.} (A) We adopt pretrained SGTMorph model~\cite{sheng_self-supervised_2025} to derive morphology-aware embeddings, further refining learned representations with triplet-margin-loss. 
(B) Gaussian mixture models partition the embeddings into morphologically coherent clusters (five for M1-EXC and M1-INH and eight for VISp). (C) Within each cluster, averaged GeneMorphGen attention matrices identify the five most prominent gene sets by column-summed attention.}
\label{fig:cluster_process}
\end{figure*}

An inhibitory interneuron cluster from M1-INH exhibits vertically elongated, thin dendrites with limited lateral expansion, corresponding to elevated attention to GS7 (neuron projection guidance), GS2 (dendrite development), and GS1 (dendrite morphogenesis). GS7 contains CELSR3, whose Celsr3–KIF2A signalling axis enforces directional persistence during neurite outgrowth by suppressing excessive side-branching, thereby maintaining an axially elongated morphology~\cite{hakanen_celsr3-kif2a_2022}. GS2 includes PTEN, a well-established negative regulator of dendritic growth, whose activity constrains progressive dendritic expansion and is consistent with the cluster’s vertically confined, horizontally sparse inhibitory morphologies~\cite{gallent_neuronal_2018}. Additionally, GS1 contains RELN, whose interneuron-derived signalling pathways have been shown to limit lateral dendritic expansion in cortical circuits~\cite{hamad_reelin_2021}. 

A VISp interneuron cluster displays sparse, irregular, radially distributed dendritic arbors characteristic of multipolar GABAergic neurons, aligning with heightened attention to GS0 (motor neuron axon guidance), GS3 (dendrite self-avoidance), and GS6 (positive regulation of neuron projection development). GS0 includes RAC3, which regulates neurite branching and synaptogenesis in interneurons and has been implicated in shaping radial dendritic organisation~\cite{de_curtis_roles_2014}. GS3 contains DSCAM, a canonical mediator of dendritic self-avoidance whose repulsive signalling enforces spatial dispersion and low local branch density, producing spread-out, star-shaped arbors~\cite{garrett_dscams_2012}. GS6 further includes NRG1, a signalling molecule selectively involved in regulating dendritic complexity and length in cortical GABAergic interneurons~\cite{unda_neuregulin-1_2016}. The coordinated attention to these gene sets is consistent with the cluster’s sparse, radially distributed morphology, supporting the model’s ability to capture biologically plausible transcriptomic–morphological relationships.

\subsection{Visualisation Implementation}\label{sec:vis_imp}
We generate aggregated gene-set attention heatmaps by grouping morphologically similar neurons and relating cluster-level attention patterns to shared structural characteristics. As shown in \Cref{fig:cluster_process} (A), SGTMorph~\cite{sheng_self-supervised_2025} provides morphology-aware embeddings that capture complex 3D structural variations beyond raw morphometric features. Fine-tuning with triplet-margin loss and a limited set of manually constructed triplets further improves within-cluster coherence and between-cluster separation. In (B), Gaussian mixture models partition the embeddings into five clusters for M1-EXC and M1-INH and eight for VISp. In (C), GeneMorphGen attention matrices are averaged within each cluster. Gene sets that interact with other sets and consistently receive high attention across cluster members are identified using the top-$k$ ($k=5$) column sums. These columns are highlighted as prominent transcriptomic signals associated with the corresponding morphological group.

\section{3D Morphology Generation Visualisations}\label{fig:morph_vis_appx}
\begin{figure*}[!h]

    \centering
    \arxivfigure[width=\linewidth,height=0.73\textheight,keepaspectratio]{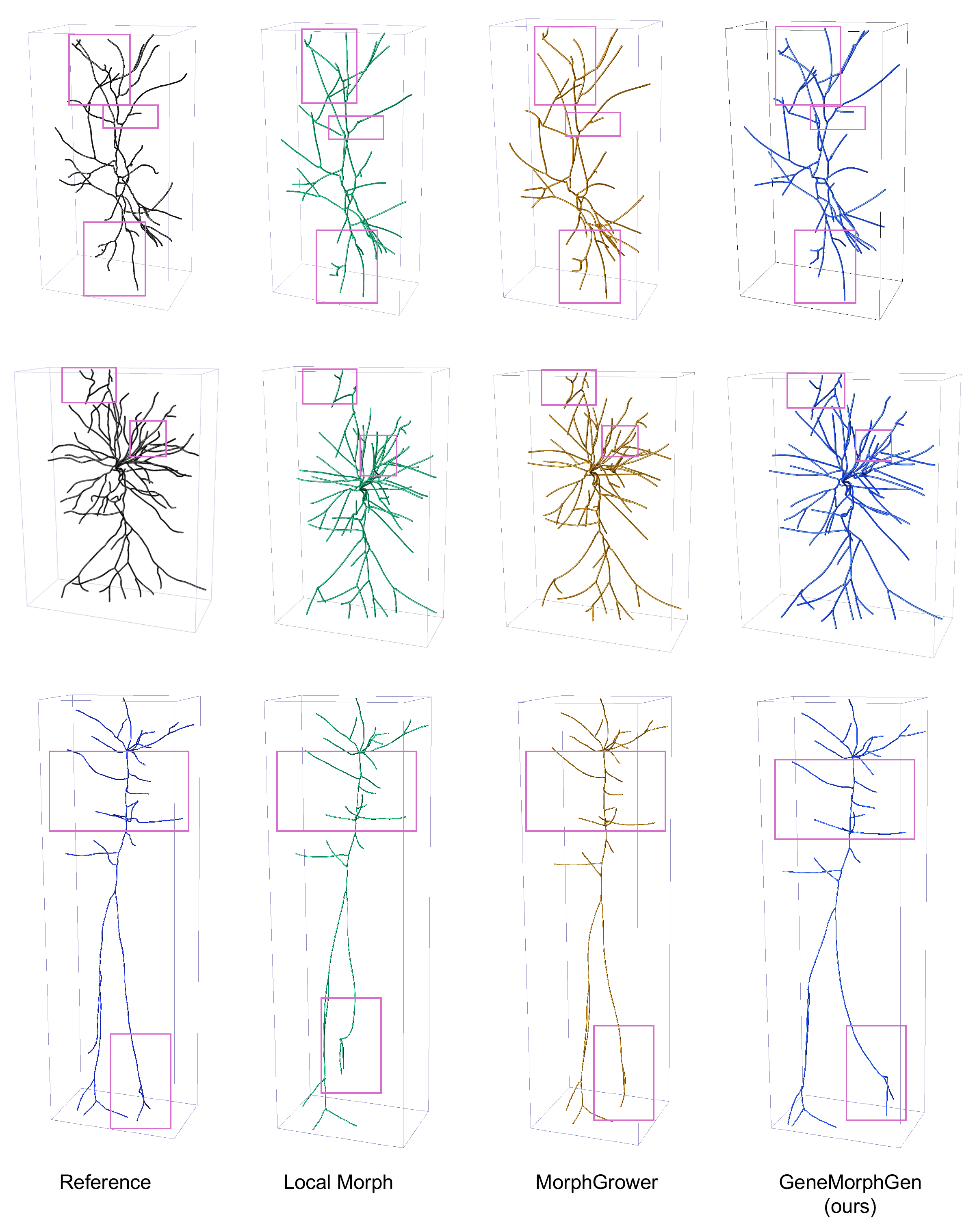}
    \caption{\textbf{Additional qualitative evaluations on the M1-EXC dataset}. The columns are colour-coded by the type of conditioning method. The reference column displays reconstructions of biological neurons. MorphGrower has local and global morphological conditioning, while GeneMorphGen has transcriptomic and local morphological conditioning. Bounding boxes highlight example locations where our framework outperforms the rest in achieving greater fidelity to reference neurons.}
    \label{fig:morphgen_vis_m1exc}
\end{figure*}

\begin{figure*}[!t]

    \centering
    \arxivfigure[width=\linewidth,height=0.73\textheight,keepaspectratio]{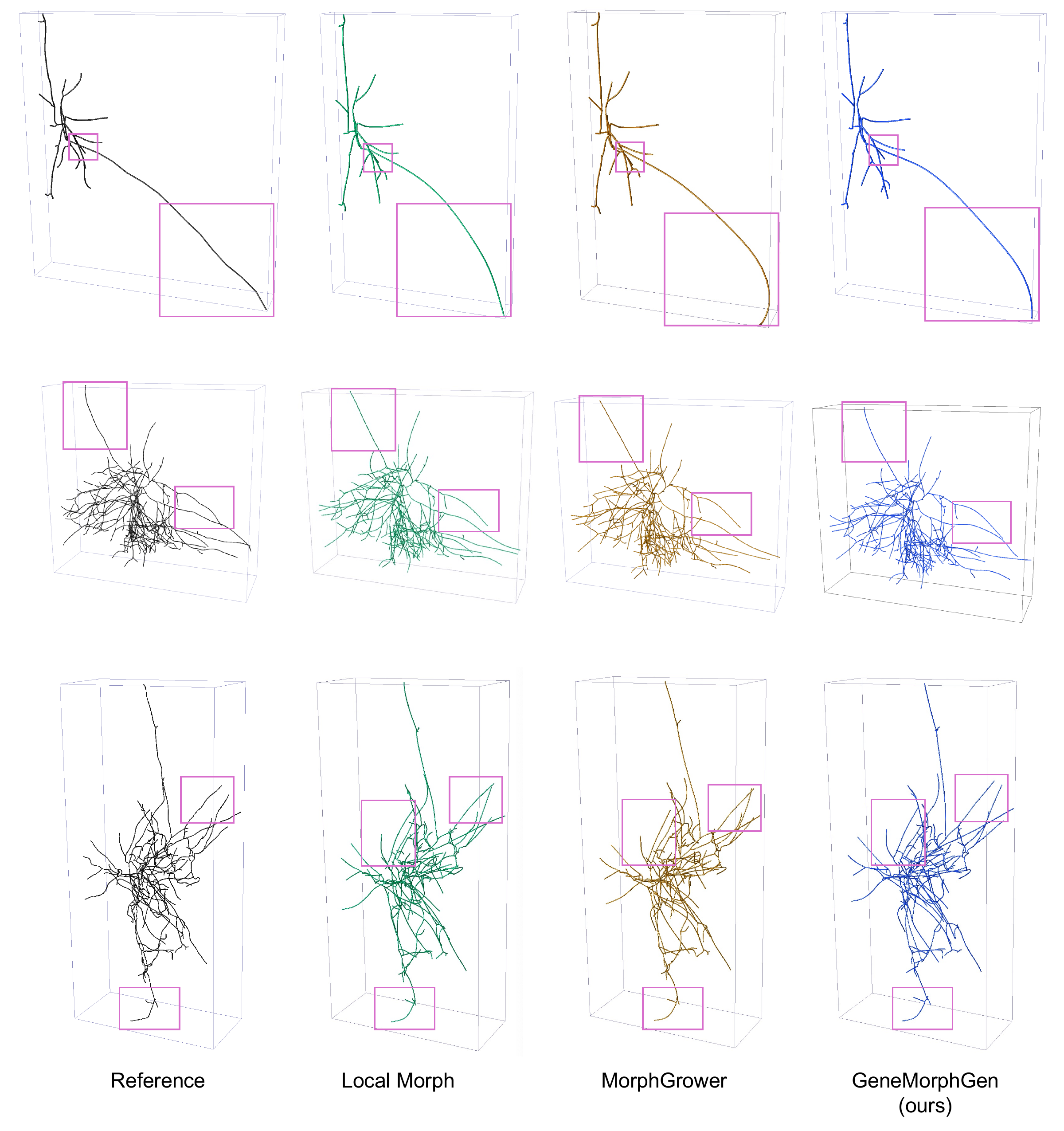}
    \caption{\textbf{Additional qualitative evaluations on the M1-INH dataset}. The columns are colour-coded by the type of conditioning method. The reference column displays reconstructions of biological neurons. MorphGrower has local and global morphological conditioning, while GeneMorphGen has transcriptomic and local morphological conditioning. Bounding boxes highlight example locations where our framework outperforms the rest in achieving greater fidelity to reference neurons.}
    \label{fig:morphgen_vis_m1inh}
\end{figure*}

\begin{figure*}[!t]

    \centering
    \arxivfigure[width=\linewidth,height=0.73\textheight,keepaspectratio]{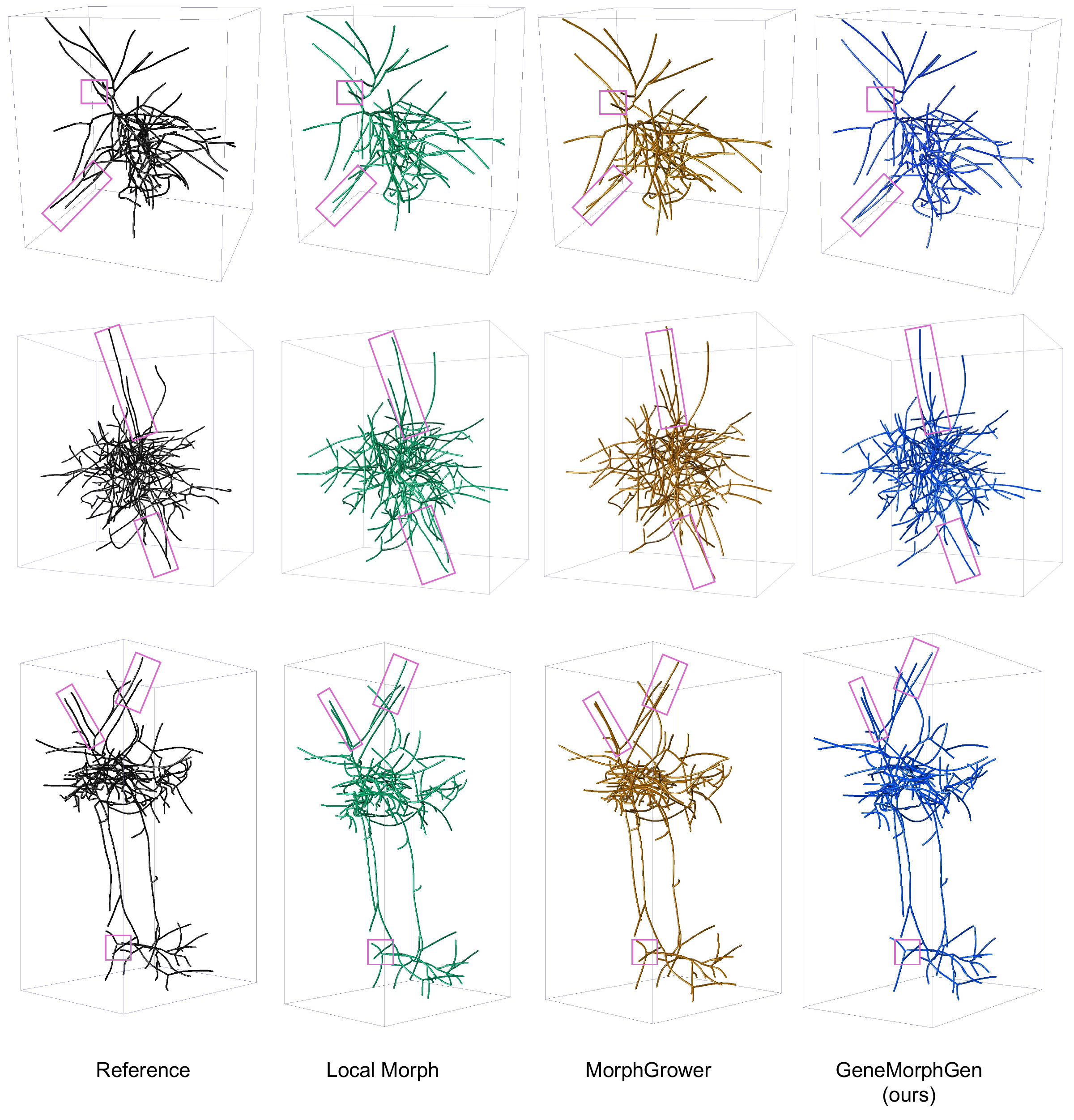}
    \caption{\textbf{Additional qualitative evaluations on the VISp dataset}. The columns are colour-coded by the type of conditioning method. The reference column displays reconstructions of biological neurons. MorphGrower has local and global morphological conditioning, while GeneMorphGen has transcriptomic and local morphological conditioning. Bounding boxes highlight example locations where our framework outperforms the rest in achieving greater fidelity to reference neurons.}
    \label{fig:morphgen_vis_visp}
\end{figure*}

We provide additional visualisations of generated 3D morphologies across the three datasets in \Cref{fig:morphgen_vis_m1exc,fig:morphgen_vis_m1inh,fig:morphgen_vis_visp}. Our multimodal framework produces neuron morphologies with enhanced branch-level fidelity to real reference neurons compared to unimodal methods. 

\end{document}